%% file: main.tex
\documentclass[dvipsnames]{article}
\ifdefined\XeTeXversion\else\pdfoutput=1\fi
\usepackage[T1]{fontenc}
\usepackage{amsmath}
\usepackage{colm2024_conference}
\makeatletter\@ifpackageloaded{newtxmath}{}{\usepackage{amssymb}}\makeatother
\usepackage{graphicx}
\usepackage{tcolorbox}
\usepackage{enumitem}
\usepackage{microtype}
\usepackage{booktabs}
\usepackage{multirow}
\usepackage{array}
\usepackage{xcolor}
\usepackage{hyperref}
\hypersetup{colorlinks=true,linkcolor=NavyBlue,citecolor=NavyBlue,urlcolor=NavyBlue}

\renewcommand{\headrulewidth}{0pt}
\fancypagestyle{firstpage}{
  \fancyhf{}
  \fancyhead[L]{%
    \IfFileExists{logo/ant-group.png}{%
      \raisebox{1mm}{\includegraphics[height=10mm]{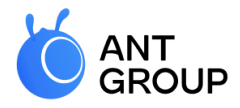}}\hspace{1.5mm}%
    }{}%
    \IfFileExists{logo/logo.png}{%
      \includegraphics[height=12mm]{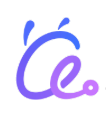}%
    }{%
      \textbf{\textcolor[HTML]{4D4D4D}{Ant Healthcare, Ant Group}}%
    }}
  \fancyfoot[C]{\thepage}
  \renewcommand{\headrulewidth}{0.4pt}
}

\newcommand{\sys}{SWE-Carve}
\newcommand{\bench}{DeeperSWE}

\makeatletter
\renewcommand{\@maketitle}{%
  \begingroup
  \parindent=0pt
  \parskip=0pt
  \centering
  {\Large\bfseries\@title\par}%
  \vspace{12pt}%
  {\@author\par}%
  \endgroup
  \vspace{14pt}%
  \thispagestyle{firstpage}%
}
\makeatother

\title{DeeperSWE: Same Repository, Deeper Tasks for Coding Agents}
\author{%
  {\rmfamily\bfseries\fontsize{10}{13}\selectfont
    Sicong Li\textsuperscript{*},
    Zhaoyang Zhu\textsuperscript{*},
    Zihan Liao\textsuperscript{*},
    Luyao Ma,
    Zhihua Zhang,
    Lei Liu\textsuperscript{$\dagger$},\endgraf
    Yue Shen\textsuperscript{$\dagger$},
    Jian Wang,
    Jinjie Gu\textsuperscript{$\dagger$}\endgraf}
  \vspace{5pt}%
  {\rmfamily\mdseries\fontsize{8}{10}\selectfont
    \textsuperscript{*}Equal contribution,\quad
    \textsuperscript{$\dagger$}Corresponding authors\endgraf}%
  \vspace{5pt}%
  {\rmfamily\bfseries\fontsize{9}{11}\selectfont
    Ant Healthcare, Ant Group\endgraf}%
  \vspace{3pt}%
  {\mdseries\fontsize{8.5}{10}\selectfont
    \texttt{lsc554382@antgroup.com}\quad\texttt{liulei1497@gmail.com}\endgraf}%
}

\begin{document}
\maketitle

\input{sections/00_abstract}

\vspace{8pt}
\noindent\begin{minipage}{\textwidth}
\centering
\makeatletter\def\@captype{figure}\makeatother
\includegraphics[width=0.98\textwidth]{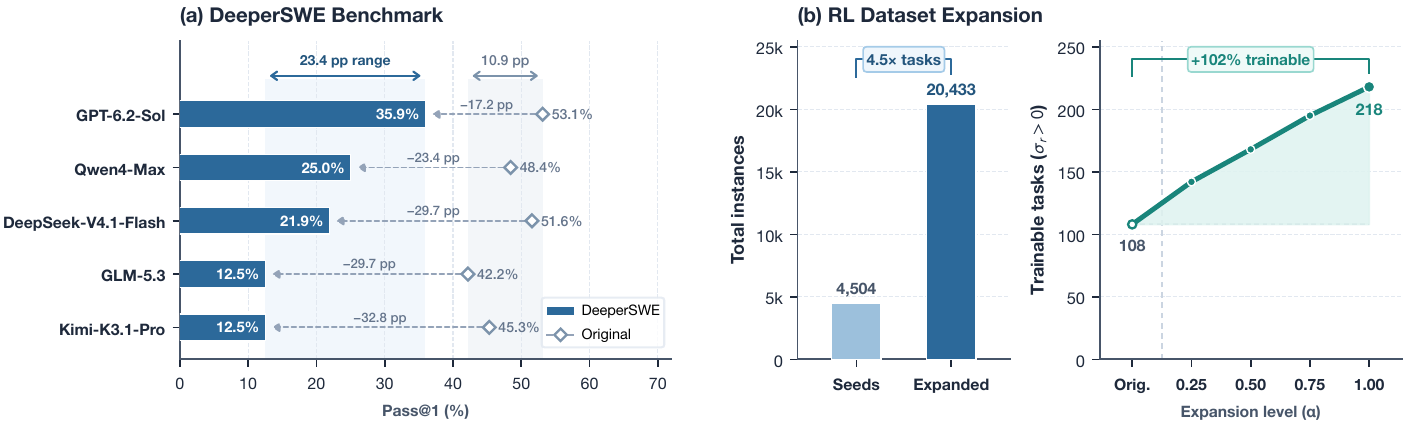}
\vspace{-3pt}
\caption{\small\textbf{Overview of \sys{}.} \textbf{(a)} Pass@1 on \mbox{\textbf{\bench{}}} ($64$ pairs): \emph{Original} denotes unmodified hard tasks from four benchmarks, and \bench{} denotes \sys{}-expanded tasks; Pass@1 falls by $17.2$--$32.8$\,pp, with scores ranging from $12.5\%$ to $35.9\%$. \textbf{(b)} Expanding three open training datasets yields $4.5\times$ more RL instances ($4{,}504 \to 20{,}433$), and cumulative trainable instances ($\sigma_r > 0$) rise from $108$ to $218$ ($+102\%$) across $363$ sampled seeds.}
\label{fig:teaser}
\end{minipage}
\clearpage

\input{sections/01_intro}
\input{sections/02_method}
\input{sections/03_benchmark}
\input{sections/03_experiments}
\input{sections/04_related_conclusion}

\bibliographystyle{colm2024_conference}
{\setlength{\bibsep}{4.5pt}
\bibliography{references}}

\clearpage
\appendix
\setcounter{topnumber}{2}
\setcounter{bottomnumber}{2}
\setcounter{totalnumber}{3}
\input{sections/appendix}

\end{document}

%% file: sections/00_abstract.tex
\begin{abstract}
Repository-level coding benchmarks and reinforcement learning (RL) datasets draw many tasks from pull requests where fixes touch only one or two functions because surrounding helper logic is already in place. As agents master these localized fixes, benchmarks lose discriminative power and within-group RL reward variance vanishes, while collecting new pull requests or synthesizing specifications risks prompt--test mismatch, reward hacking, and costly container setup.
We introduce \textbf{\sys{}}, a deterministic method that expands tasks from existing benchmarks and RL datasets while preserving the issue description, test patch, and base Docker environment. Given a passing reference patch, \mbox{\sys{}} traces the call graph and runs tests without invoking an LLM to identify supporting functions whose removal breaks passing tests.
Removing varying fractions of these functions from the base commit creates multiple difficulty levels where agents must resolve the issue and restore missing code. Auditing $12{,}550$ failed assertions on our benchmark shows that $89.8\%$ reflect requirements inferable from the issue and remaining code, and we exclude the remaining false-negative tests for accurate scoring. For evaluation, we construct \mbox{\textbf{\bench{}}}, a multi-file benchmark of $64$ tasks ($\ge 3$ modified files and $\ge 150$ removed lines across seven languages) expanded from challenging tasks across four benchmarks: all five frontier models drop by 17.2--32.8 points in Pass@1 (scoring 12.5\%--35.9\%), widening the top model's lead from 1.6 to 10.9 points. For RL training, expanding 4,504 verified seeds from three open datasets yields 20,433 multi-level instances across seven languages ($4.5\times$). On 363 sampled seeds with complete rollouts, trainable instances with nonzero reward variance rise from 108 to 218 (+102\%). Our code and datasets will be publicly released.
\end{abstract}

%% file: sections/01_intro.tex
\section{Introduction}
\label{sec:intro}

Repository-level coding tasks have become a standard testbed for evaluating coding agents and training them with reinforcement learning (RL) \citep{jimenez2024swebench,pan2024swegym,jain2025r2egym,wei2025swerl}. In this setting, an agent is given an issue description and a codebase and must produce a patch that passes an executable test suite. The test suite serves as an automatic evaluator at inference time and as a verifiable reward signal during RL training. Although agents can access the entire repository, many fixes from real pull requests (PRs) are localized to one or two functions. As current agents become increasingly reliable on such localized tasks, these tasks become less useful both for evaluation and for RL. Benchmark scores offer less separation between models, and in methods such as Group Relative Policy Optimization (GRPO) \citep{shao2024deepseekmath}, tasks with uniformly successful rollouts yield zero within-group reward variance and therefore no learning signal.

Both issues highlight the need for harder tasks, yet high-quality seed tasks are limited. Beyond mining new PRs, prior work has considered injecting synthetic bugs, generating issue descriptions, mutating tests, and reimplementing modules from scratch \citep{yang2025swesmith,jain2025r2egym,sonwane2025bugpilot,zhang2025sweflow,zhao2025commit0,tian2026repofactory}. However, synthesizing or modifying task specifications can introduce additional mismatches: tests may reject valid fixes, incomplete coverage may permit reward hacking, and bringing in new repositories often requires substantial container setup and validation effort. Instead of creating new specifications or containers, we expand verified tasks from existing benchmarks and RL datasets across multiple difficulty levels, while preserving the original issue descriptions, test patches, and base Docker environments.

We implement this idea in \textbf{\sys{}} (Figure~\ref{fig:overview}), a deterministic method that expands coding tasks from a passing reference patch without invoking large language models (LLMs). In localized fixes, agents often rely on existing helper functions in the repository rather than re-implementing them. By removing selected supporting functions from the base commit, \textbf{\sys{}} requires the agent to both resolve the issue and reconstruct the missing logic.

To identify which functions to remove, \mbox{\sys{}} starts from the passing codebase obtained by applying the reference patch to the base commit.
It traces the call graph from functions modified by the reference patch or referenced by the test patch, removes each candidate function in isolation, and retains only removals that cause a passing target test to fail.
\mbox{\sys{}} then removes a fraction $\alpha \in [0,1]$ of these verified functions from the base commit and confirms that reapplying the full diff against the passing codebase passes the entire test suite.
Once the verified removals are recorded, varying $\alpha$ produces multiple difficulty levels without additional test probing or new base environment builds.

A natural concern is that removing supporting code without updating the issue description could leave tasks underspecified if tests check unstated internal conventions. To address this concern, we audit $12{,}550$ failed test assertions on our evaluation benchmark: $89.8\%$ stem from inferable public requirements, while the remaining $10.2\%$ false negatives ($99.2\%$ of which come from one parameterized Go test suite, with $<0.3\%$ across the other $63$ tasks) are excluded during benchmark scoring; supplementary audits on Verified Hard and a held-out RL split find $0.0\%$ and $1.1\%$ false negatives, respectively.

For evaluation, we apply \mbox{\sys{}} to challenging task subsets from four established benchmarks (seed selection in Appendix~\ref{app:dataset_breakdowns}) to construct \mbox{\textbf{\bench{}}}, a benchmark of $64$ multi-file coding task pairs spanning seven languages where each expansion modifies at least $3$ source files and removes at least $150$ lines of code (LOC). On \mbox{\bench{}}, all five frontier models show Pass@1 drops of 17.2--32.8 percentage points, with scores ranging from 12.5\% to 35.9\%. This widens \mbox{GPT-6.2-Sol}'s lead over the next-best model from 1.6 to 10.9 points. Splitting \mbox{\bench{}} into \textbf{Medium} (150--999 removed LOC) and \textbf{Hard} (at least 1,000 removed LOC) tasks further reveals a ranking reversal: \mbox{Qwen4-Max} and \mbox{DeepSeek-V4.1-Flash} tie for first on Medium tasks at 37.0\%, compared with 33.3\% for \mbox{GPT-6.2-Sol}, whereas on Hard tasks \mbox{GPT-6.2-Sol} scores 37.8\% while the other four models score between 2.7\% and 16.2\%.

For RL training, we apply \mbox{\sys{}} to 4,504 verified seed tasks from three open training datasets and produce 20,433 multi-level instances across seven programming languages (4.5$\times$). To assess whether expansion restores GRPO learning signal, we evaluate \mbox{Ling-3.0-Flash} with four rollouts per task across five expansion levels on a held-out sample. Across the 363 seed tasks with complete four-rollout evaluations at all five levels, Pass@4 falls from 48.5\% on the original tasks to 8.5\% at full expansion ($\alpha = 1$). Among the 68 seed tasks solved on all four original rollouts, 17 of 68 (25.0\%) recover nonzero reward variance at one or more expanded levels (alongside 8 previously zero-pass seeds), increasing unique trainable seed tasks from 108 to 133 (+23.1\%). Pooling 1,402 deduplicated expanded variants with the 363 original tasks increases trainable task instances with nonzero reward variance from 108 to 218 (+102\%).

\paragraph{Our contributions are as follows.}
\begin{itemize}[leftmargin=*,topsep=3pt,itemsep=2pt]
  \item We introduce \mbox{\textbf{\sys{}}}, a deterministic method that expands task difficulty across multiple levels from a passing reference patch without invoking LLMs, removing test-verified supporting functions while preserving the issue description, test patch, and base Docker environment (Section~\ref{sec:method}).
  \item We construct \mbox{\textbf{\bench{}}}, a $64$-task multi-file evaluation benchmark ($\ge 3$ modified files and $\ge 150$ removed LOC across four source benchmarks and seven languages), and expand three open training datasets into $20{,}433$ multi-level RL instances across seven languages, auditing failed assertions and excluding false-negative tests from benchmark scoring (Section~\ref{sec:suites_and_audit}). All code and datasets will be publicly released.
  \item We show that on \mbox{\bench{}}, \mbox{\sys{}} induces a consistent $17.2$--$32.8$\,pp Pass@1 drop across five frontier models, uncovers a $23.4$\,pp spread ($+10.9$\,pp \#1 lead), and reveals a ranking reversal between Medium ($150$--$999$ LOC) and Hard ($\ge 1{,}000$ LOC) tasks, while increasing trainable RL instances with nonzero reward variance by $+102\%$ (Section~\ref{sec:experiments}).
\end{itemize}

%% file: sections/02_method.tex
\section{Method}
\label{sec:method}

Given a passing reference patch, \mbox{\sys{}} expands repository-level coding tasks in place without invoking an LLM or modifying the original issue description, test patch, or base Docker environment. After defining our problem setup and validity conditions (Section~\ref{sec:formulation}), Figure~\ref{fig:overview} illustrates the three deterministic stages of \mbox{\sys{}}: (1) \emph{call-graph discovery} of candidate supporting functions on the gold-patched codebase (Section~\ref{sec:adaptive_probing}); (2) \emph{test-verified removal} via full deletion or signature stubs (Section~\ref{sec:two_tier_carving}); and (3) \emph{multi-level expansion} by removing a chosen fraction $\alpha \in [0, 1]$ of verified functions from the base commit (Section~\ref{sec:rl_curriculum}).

\subsection{Problem Setup}
\label{sec:formulation}

A repository-level coding task is defined by $\tau = (B, I, G, T_{\text{eval}}, \mathcal{E})$, consisting of a base commit $B$, an issue description $I$, a gold patch $G$ (or a verified passing patch when no human patch is available), an evaluation test suite $T_{\text{eval}} =\allowbreak T_{\text{F2P}} \cup T_{\text{P2P}}$ (fail-to-pass target tests and pass-to-pass regression tests), and a Docker image $\mathcal{E}$. Applying $G$ to $B$ produces the gold-patched codebase $R = B \oplus G$, which passes all tests: $\text{Exec}_{\mathcal{E}}(R, T_{\text{eval}}) = \text{Pass}$.

Inspired by differential program carving \citep{elbaum2006carving}, \mbox{\sys{}} selects non-overlapping function-removal operations $\mathcal{M} = \{(f_i, \mu_i)\}_{i=1}^{m}$ on production functions outside $G$. Applying $\mathcal{M}$ to the base commit yields an expanded starting snapshot $B' = B \ominus \mathcal{M}$ and task $\tau' = (B', I, G', T_{\text{eval}}, \mathcal{E})$ with $I$, $T_{\text{eval}}$, and $\mathcal{E}$ unchanged. To ensure every expanded task is valid and non-trivial, $\mathcal{M}$ must satisfy three conditions:
\begin{itemize}[leftmargin=*,nosep,topsep=3pt]
  \item \textbf{Individual Test Impact:} Removing each function $(f_i, \mu_i) \in \mathcal{M}$ on its own from $R$ must cause at least one target test to fail, ruling out dead or unexercised helpers:
  \begin{equation}
    \forall (f_i, \mu_i) \in \mathcal{M}, \quad \text{Exec}_{\mathcal{E}}\!\left(R \ominus \{(f_i, \mu_i)\},\, T_{\text{eval}}\right) = \text{Fail}_{\text{target}}.
    \label{eq:individual_impact}
  \end{equation}
  \item \textbf{Clean Test Execution:} Test collection, setup, and teardown on the combined snapshot $B'$ must run normally without import crashes or collection errors masking real test outcomes.
  \item \textbf{Exact Solution Replay:} Taking the full diff $G' = \text{Diff}(B', R)$ against $R$ must deterministically recover $R$ and pass the entire test suite:
  \begin{equation}
    B' \oplus G' = R \quad \text{and} \quad \text{Exec}_{\mathcal{E}}\!\left(B' \oplus G',\, T_{\text{eval}}\right) = \text{Pass}.
    \label{eq:exact_replay}
  \end{equation}
\end{itemize}

\subsection{Call-Graph Discovery}
\label{sec:adaptive_probing}

\begin{figure}[t]
\centering
\includegraphics[width=\textwidth]{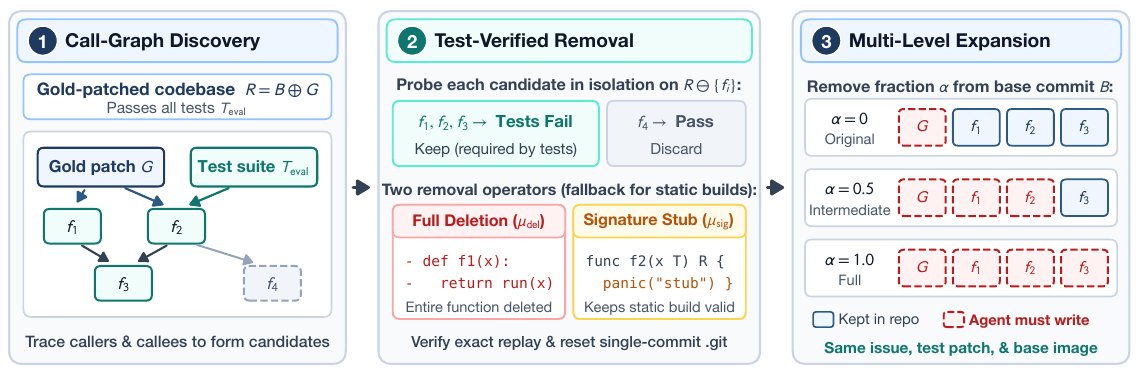}
\vspace{-5pt}
\caption{\small\textbf{Overview of \sys{}.} \textbf{(1) Call-Graph Discovery:} On the gold-patched codebase $R = B \oplus G$, \sys{} traces callers and callees from the gold patch $G$ and test suite $T_{\text{eval}}$ to collect candidate helpers ($f_1, \dots, f_4$). \textbf{(2) Test-Verified Removal:} Probing each candidate in isolation against $T_{\text{eval}}$ keeps functions required by the tests ($f_1, f_2, f_3$) while discarding unused ones ($f_4$), falling back from full deletion ($\mu_{\text{del}}$) to a signature stub ($\mu_{\text{sig}}$) when needed for static compilation. \textbf{(3) Multi-Level Expansion:} Removing a fraction $\alpha \in [0, 1]$ of verified functions from the base commit $B$ creates multiple difficulty levels reusing the same base Docker environment.}
\label{fig:overview}
\end{figure}

Testing every function in a large repository ($10^3$--$10^5$ functions) inside Docker is prohibitively slow, whereas restricting candidates to the file modified by $G$ misses cross-file dependencies. \mbox{\sys{}} builds a static call graph $\mathcal{G}_{\text{code}} = (\mathcal{V}, \mathcal{E}_{\text{call}})$ over $R$ and traverses both callees and callers starting from two seed sets: functions modified by the gold patch ($S_G$) and functions directly referenced by the tests ($S_T$). Excluding test, third-party, and auto-generated directories yields a bounded candidate set $\mathcal{V}_{\text{cand}}$.

Static call graphs still include branches that never run during testing (such as $f_4$ in Figure~\ref{fig:overview}), whereas functions actually exercised by $T_{\text{eval}}$ tend to cluster along active call chains. Rather than probing $\mathcal{V}_{\text{cand}}$ in an arbitrary order, we prioritize candidates whose already-probed call-graph neighbors broke tests. Specifically, for an unprobed candidate $v \in \mathcal{V}_{\text{cand}}$ whose probed neighbors have produced $n_{\text{hit}}(v)$ target test failures, $n_{\text{miss}}^{\text{full}}(v)$ full-suite passes, and $n_{\text{miss}}^{\text{sub}}(v)$ fast-subset passes, we estimate its failure probability via a smoothed Beta ratio:
\begin{equation}
  \hat{p}(v) = \frac{1 + 2\,n_{\text{hit}}(v)}{2 + 2\,n_{\text{hit}}(v) + n_{\text{miss}}^{\text{full}}(v) + \gamma\,n_{\text{miss}}^{\text{sub}}(v)}, \qquad \gamma = 0.25.
  \label{eq:beta_prior}
\end{equation}
Passing neighbors gently lower $\hat{p}(v)$ without hard-pruning downstream functions, since a wrapper may pass a fast test subset while its deeper callees remain essential. At each step, we probe candidates with the highest score $\text{Priority}(v) = \hat{p}(v)\cdot(1 + |\mathcal{N}_{\text{unprobed}}(v)|)/\hat{c}(v)$, where $\mathcal{N}_{\text{unprobed}}(v)$ is $v$'s unprobed neighborhood and $\hat{c}(v)$ is a normalized probe-cost weight (equal to $1$ under uniform test subsets), while reserving every fourth slot for breadth-first exploration across under-sampled files. Probes run in parallel containers and stop once $\mathcal{V}_{\text{cand}}$ is exhausted, the probe budget is reached, or three consecutive batches yield no hits (Appendix~\ref{app:details}).

\subsection{Test-Verified Removal}
\label{sec:two_tier_carving}

In dynamically typed languages (Python, JavaScript, Ruby, PHP) or self-contained helpers, deleting an entire function works cleanly. In statically typed or compiled languages (Go, Java, Rust, TypeScript), however, deleting a function referenced by other files can break compilation before $T_{\text{eval}}$ can run. \mbox{\sys{}} handles both cases with two removal operators $\mu \in \{\mu_{\text{del}}, \mu_{\text{sig}}\}$:
\begin{itemize}[leftmargin=*,nosep,topsep=3pt]
  \item \textbf{Full Deletion ($\mu_{\text{del}}$):} Deletes the entire function definition, type signature, docstring, and body, requiring the agent to infer the helper's interface and behavior from its callers.
  \item \textbf{Signature Stub ($\mu_{\text{sig}}$):} Keeps the function signature, removes all docstrings, comments, and body logic, satisfies strict compiler checks (e.g., handling unused imports in Go or unused parameters in TypeScript), and raises a runtime error when called.
\end{itemize}
When combining all verified candidates into $B'$, \mbox{\sys{}} runs the full test harness on both $B'$ and $B' \oplus G'$, automatically downgrading any $\mu_{\text{del}}$ that breaks compilation or test collection to $\mu_{\text{sig}}$ (or dropping incompatible spans) until Equations~\ref{eq:individual_impact}--\ref{eq:exact_replay} hold (language-specific defaults in Appendix~\ref{app:profiles}).

\paragraph{Git History Cleanup.}
If function removals were applied as a new Git commit on top of $B$, an agent with shell access could trivially recover the deleted code via \texttt{git log} or \texttt{git show}. Each task environment therefore applies the removal patch at setup time, deletes \texttt{.git}, re-initializes a single clean commit, binds the grading base commit to that commit, and disables network access during evaluation (Appendix~\ref{app:zero_leakage}).

\subsection{Multi-Level Expansion}
\label{sec:rl_curriculum}

We sort all verified removals $\mathcal{M}_{\max}$ by their call-graph distance (hop count) from $S_G \cup S_T$ and record their line spans in a manifest file. Selecting a fraction $\alpha \in [0, 1]$ generates a family of tasks $\{\tau_\alpha\}_{\alpha \in [0, 1]}$ at different difficulty levels reusing the base Docker environment $\mathcal{E}$, with no further test probing or new dependency builds:
\begin{equation}
  B'_{\alpha} = B \ominus \mathcal{M}_{\alpha}, \qquad \mathcal{M}_{\alpha} \subseteq \mathcal{M}_{\max}, \quad \left|\mathcal{M}_{\alpha}\right| = \lceil \alpha \left|\mathcal{M}_{\max}\right| \rceil,
  \label{eq:curriculum}
\end{equation}
where $\mathcal{M}_\alpha$ takes the first $\lceil \alpha |\mathcal{M}_{\max}| \rceil$ hop-ordered removals ($\alpha{=}0$ gives the original base commit $B$; $\alpha{=}1$ removes all verified functions). In practice, we instantiate five levels $\alpha \in \{0, 0.25, 0.50, 0.75, 1.0\}$ and deduplicate consecutive $\alpha$ levels that map to the same removal-prefix size (as well as identical patches within each evaluated seed; Appendix~\ref{app:details}).

Varying $\alpha$ directly addresses vanishing reward variance in group-relative RL such as GRPO \citep{shao2024deepseekmath}. When a policy samples $k$ rollouts with binary test outcomes $r_1, \dots, r_k \in \{0, 1\}$ and pass rate $\hat{p} = \frac{1}{k}\sum_{j=1}^k r_j$, the within-group reward standard deviation $\sigma_r = \sqrt{\hat{p}(1-\hat{p})}$ drops to zero at both extremes: easy tasks at $\alpha{=}0$ often pass every rollout ($\hat{p}{=}1 \Rightarrow \sigma_r{=}0$), whereas removing all helpers at $\alpha{=}1$ can make a task too hard to pass ($\hat{p}{=}0 \Rightarrow \sigma_r{=}0$). Intermediate levels $\alpha \in (0, 1)$ shift already-solved tasks back into the regime $0 < \hat{p} < 1$ ($\sigma_r > 0$), providing informative training instances from existing seed tasks.

%% file: sections/03_benchmark.tex
\section{Dataset Construction}
\label{sec:suites_and_audit}
\label{sec:benchmark}

\mbox{\sys{}} is applied to construct DeeperSWE from four established coding benchmarks and to expand an RL training corpus from three open training datasets. We evaluate component ablations and specification validity.

\subsection{Benchmark and RL Datasets}
\label{sec:construction_funnel}

\paragraph{The \bench{} Benchmark.}
To evaluate frontier coding agents under controlled increases in multi-file difficulty, we apply \mbox{\sys{}} to challenging subsets of four established benchmarks: DeepSWE \citep{huang2026deepswe}, the hard split of SWE-bench Verified (estimated human effort $\ge 1$ hour) \citep{jimenez2024swebench,openai2024verified}, SWE-bench Pro (v2 release) \citep{deng2025swebenchpro,dan2026swebenchprov2}, and SWE-bench Multilingual \citep{yang2025swesmith}. To select substantially broader multi-file tasks beyond localized edits, we retain verified offline expansions that modify at least $3$ source files and remove at least $150$ lines of code (selection protocol in Appendix~\ref{app:dataset_breakdowns}).

This yields \mbox{\textbf{\bench{}}}, a benchmark of $64$ task pairs across $51$ repositories and seven programming languages (Table~\ref{tab:suite_overview}, top; Figure~\ref{fig:benchmark_stats}(a--b); per-language breakdown in Appendix Table~\ref{tab:benchmark_stats}). The expanded tasks average $29.8$ modified files (median $14.5$; range $3$--$470$), $156.0$ removed functions (median $82.5$; $9{,}985$ in total, of which $91.7\%$ use full deletion $\mu_{\text{del}}$), and $2{,}662$ removed lines of code (median $1{,}256.5$; range $163$--$20{,}730$). The language distribution is Python ($25$ tasks), TypeScript ($20$), Go ($8$), JavaScript ($4$), Rust ($4$), PHP ($2$), and Ruby ($1$).

\mbox{\bench{}} includes $45$ tasks from DeepSWE ($38.6$ modified files and $3{,}543$ removed LOC on average), $9$ from SWE-bench Verified Hard ($9.6$ files and $383$ LOC), $7$ from SWE-bench Pro ($7.9$ files and $587$ LOC), and $3$ from SWE-bench Multilingual ($10.0$ files and $1{,}124$ LOC). The three non-DeepSWE suites together contribute $29.7\%$ ($19/64$) of the tasks. DeepSWE contributes the largest share because its feature-level test suites exercise broad cross-module call graphs, whereas PR-centric suites cover narrower execution paths. For depth analysis, we divide \mbox{\bench{}} into \textbf{Medium} ($150$--$999$ removed LOC, $27$ tasks) and \textbf{Hard} ($\ge 1{,}000$ removed LOC, $37$ tasks) tiers.

\begin{table}[t]
\centering
\scriptsize
\setlength{\tabcolsep}{3.8pt}
\resizebox{\textwidth}{!}{%
\begin{tabular}{@{}lllccccc@{}}
\toprule
& & & & & \multicolumn{3}{c}{\textbf{Removed Code per Task ($\alpha = 1.0$)}} \\
\cmidrule(l){6-8}
\textbf{Source Dataset} & \textbf{Ref.\ Patch} & \textbf{Languages} & \textbf{Seeds} & \textbf{Instances} & \textbf{Funcs (Mean / Med.)} & \textbf{LOC (Mean / Med.)} & \textbf{Full-Del ($\mu_{\text{del}}$)} \\
\midrule
\multicolumn{8}{@{}l}{\emph{A. \bench{} Evaluation Benchmark ($\ge 3$ modified files \& $\ge 150$ removed LOC; paired original $\alpha = 0$ vs.\ expanded $\alpha = 1.0$)}} \\
DeepSWE \citep{huang2026deepswe} & Human gold & 5 (Py, TS, Go, JS, Rs) & $45$ & $45$ pairs & $208.7$ / $101$ & $3{,}543$ / $1{,}887$ & $92.5\%$ \\
SWE-bench Verified Hard \citep{openai2024verified} & Human gold & 1 (Py) & $9$ & $9$ pairs & $21.4$ / $20$ & $383$ / $413$ & $65.8\%$ \\
SWE-bench Pro (v2) \citep{dan2026swebenchprov2} & Human gold & 3 (Py, Go, TS) & $7$ & $7$ pairs & $20.9$ / $18$ & $587$ / $556$ & $62.3\%$ \\
SWE-bench Multilingual \citep{yang2025swesmith} & Human gold & 2 (PHP, Rb) & $3$ & $3$ pairs & $85.3$ / $112$ & $1{,}124$ / $836$ & $96.9\%$ \\
\textbf{\bench{} Total} & \textbf{Human gold} & \textbf{7 (Py, TS, Go, JS, Rs, PHP, Rb)} & \textbf{$64$} & \textbf{$64$ pairs} & \textbf{$156.0$ / $82.5$} & \textbf{$2{,}662$ / $1{,}256.5$} & \textbf{$91.7\%$} \\
\midrule
\multicolumn{8}{@{}l}{\emph{B. RL Dataset Expansion (five levels $\alpha \in \{0, 0.25, 0.50, 0.75, 1.0\}$ deduplicated by removal prefix; reusing base Docker images)}} \\
Multi-SWE-RL \citep{zan2025multiswebench} & Human gold & 4 (Go, Java, JS, TS) & $1{,}788$ & $8{,}913$ ($5.0\times$) & $30.9$ / $27$ & $2{,}278$ / $1{,}802$ & $17.4\%$ \\
SWE-rebench-V2 \citep{badertdinov2026swerebenchv2} & Human gold & 6 (Py, Go, TS, JS, Rs, PHP) & $1{,}457$ & $5{,}799$ ($4.0\times$) & $11.4$ / $7$ & $378$ / $154$ & $39.2\%$ \\
MiMo-V2.6-RL-oss \citep{xiaomi2026mimo} & Passing rollout & 6 (Py, Go, JS, TS, PHP, Rs) & $1{,}259$ & $5{,}721$ ($4.5\times$) & $14.3$ / $10$ & $549$ / $217$ & $59.0\%$ \\
\textbf{Expanded RL Total} & \textbf{Gold + Rollout} & \textbf{7 languages (+Java)} & \textbf{$4{,}504$} & \textbf{$20{,}433$ ($4.5\times$)} & \textbf{$19.9$ / $18$} & \textbf{$1{,}180$ / $424$} & \textbf{$29.8\%$} \\
\bottomrule
\end{tabular}%
}
\vspace{2pt}
\caption{\small\textbf{Summary of constructed benchmark and RL datasets.} Per-task statistics report the mean and median number of removed functions and removed lines of code (LOC) at full expansion ($\alpha{=}1.0$), along with the share of removed functions deleted completely ($\mu_{\text{del}}$, with the remainder replaced by compiler-compatible signature stubs $\mu_{\text{sig}}$; per-language breakdowns and filtering yields in Appendix Tables~\ref{tab:benchmark_stats}, \ref{tab:rl_pool_stats}, and \ref{tab:cross_source_lang_breakdown}).}
\label{tab:suite_overview}
\label{tab:cross_source_scaling}
\end{table}

\paragraph{RL Dataset Expansion.}
To evaluate large-scale task expansion across both dynamic and statically compiled repositories, we run the same deterministic pipeline on three open training datasets: Multi-SWE-RL \citep{zan2025multiswebench}, SWE-rebench-V2 \citep{badertdinov2026swerebenchv2}, and MiMo-V2.6-RL-oss \citep{xiaomi2026mimo} (Table~\ref{tab:suite_overview}, bottom; length distributions in Appendix Figure~\ref{fig:horizon_complexity}). Although SWE-rebench-V2 serves as a general-purpose training corpus for both SFT and RL, we construct an RL-focused subset by selecting non-trivial tasks with reference gold patches exceeding $200$ lines that pass offline oracle test verification ($2{,}000$ oracle-verified tasks yielding $1{,}457$ expanded seeds; selection protocol in Appendix~\ref{app:dataset_breakdowns}). Together, these corpora span seven languages---including statically typed Go, Rust, TypeScript, and Java ($98.9\%$ verified yield across $628$ Java tasks in Multi-SWE-RL)---and expand $4{,}504$ verified seeds into $20{,}433$ multi-level RL instances (deduplicated across identical removal prefixes) while reusing existing base Docker environments. Notably, because MiMo-V2.6-RL-oss provides executable test suites without human reference fixes, we bootstrap its passing reference patch $G$ from verified agent rollouts before running the LLM-free \mbox{\sys{}} removal pipeline. For each dataset, we hold out $150$ seeds for five-level difficulty calibration (enforcing a strict repository-disjoint split with $0$ shared repositories between the $1{,}261$-seed training split and $150$-seed held-out split on SWE-rebench-V2, and seed-disjoint splits on Multi-SWE-RL and MiMo-V2.6-RL-oss).

\begin{figure}[t]
\centering
\includegraphics[width=\textwidth]{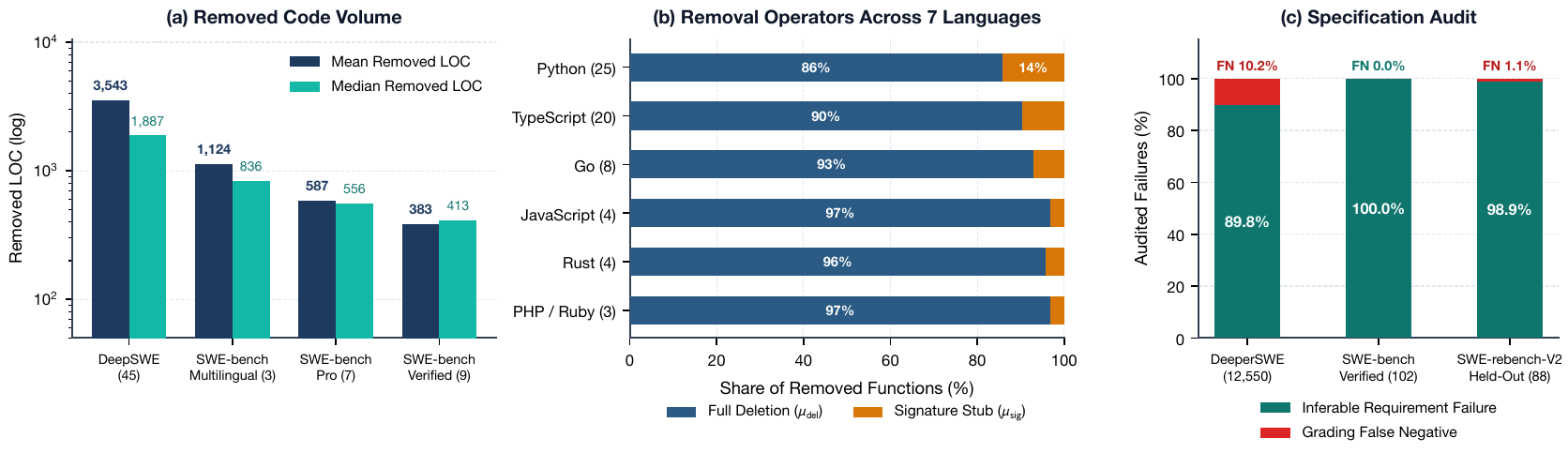}
\vspace{-3pt}
\caption{\small\textbf{Removed code volume, operator mix, and specification audit on \bench{}.} \textbf{(a)} Mean and median removed lines per task across the four source benchmarks in \bench{} ($64$ task pairs). \textbf{(b)} Full deletion ($\mu_{\text{del}}$) versus signature stub ($\mu_{\text{sig}}$) shares across seven languages ($91.7\%$ $\mu_{\text{del}}$ overall). \textbf{(c)} Specification audit across failed assertions ($89.8\%$--$100.0\%$ stem from inferable requirements; remaining false-negative tests are excluded from benchmark scoring).}
\label{fig:benchmark_stats}
\end{figure}

\subsection{Component Ablations}
\label{sec:pipeline_ablations}
\label{sec:rq2_ablation}

\paragraph{Necessity of Signature Stubs.}
Comparing our two-operator design ($\mu_{\text{del}} + \mu_{\text{sig}}$) against full deletion ($\mu_{\text{del}}$) alone shows why compiler-compatible stubs are essential in statically typed languages (Appendix Figure~\ref{fig:search_and_failure}(a)). Only $35.8\%$ ($522/1{,}457$) of verified seeds on SWE-rebench-V2 ($3.8\%$ in Go, $0.0\%$ in Rust) and $23.9\%$ ($428/1{,}788$) on Multi-SWE-RL ($0.0\%$ in Java, $0.7\%$ in Go) admit at least one full-deletion removal. Enabling $\mu_{\text{sig}}$ restores coverage across compiled languages and increases mean removed code across all $4{,}504$ RL seeds by $2.67\times$ ($442.2 \to 1{,}180.2$ LOC). Even in Python, dropping $\mu_{\text{sig}}$ lowers Yield@64 from $73.8\%$ to $31.0\%$ due to top-level imports (Appendix Table~\ref{tab:ablation_search}).

\paragraph{Probing Efficiency and Git History Cleanup.}
Counterfactual replay across $3{,}776$ container probes on $42$ Python tasks (Appendix Table~\ref{tab:ablation_search}) shows that same-file heuristics plateau early ($71.4\%$ yield) because they miss cross-file callees, whereas test-guided neighborhood probing improves Hit Rate@32 by $+16.2\%$ relatively ($+1.2$\,pp, $8.6\%$ vs.\ $7.4\%$) over static BFS while matching the top $73.8\%$ yield with higher removed LOC ($120.0$ vs.\ $119.8$). Furthermore, evaluating \texttt{Qwen4-Max} and \texttt{DeepSeek-\allowbreak V4.1-\allowbreak Flash} on $30$ Verified Hard tasks before versus after wiping \texttt{.git} confirms that retaining prior commits inflates Pass@1 by $+10.0$\,pp on both models ($60.0\% \to 50.0\%$ and $50.0\% \to 40.0\%$) via \texttt{git log -p} inspection (Appendix~\ref{app:zero_leakage}). All experiments therefore enforce single-commit \texttt{.git} reset and zero network access.

\subsection{Specification Audit}
\label{sec:fairness_audit}

Removing internal functions without editing the issue description $I$ is valid only if the required behavior remains inferable from $I$ and the remaining codebase $B'$. On our evaluation benchmark suites, we audit failed test assertions under a solver-visible boundary exposing $I$, $B'$, the agent's patch, and the test traceback---without $G$ or test source code---and verify citations programmatically ($100\%$ agreement between two auditors on a $342$-assertion parameterized calibration subset; Appendix~\ref{app:audit}).

Unstated private conventions account for only a small fraction of failures (Figure~\ref{fig:benchmark_stats}(c)): across all $12{,}550$ audited assertion failures on the non-Verified-Hard tasks of \mbox{\bench{}}, $89.8\%$ ($11{,}272/12{,}550$) stem from requirements inferable from $I$ and call-site contracts in $B'$, while the remaining $10.2\%$ ($1{,}278$ assertions---$1{,}268$ from a single parameterized Go test suite in \texttt{expr-try-catch-errors} and only $10$ assertions, $<0.3\%$, across the other $63$ tasks) are verified false negatives excluded in our clean benchmark grading (Appendix~\ref{app:audit}). Two supplementary sampled audits reviewing $102$ classified cases on Verified Hard and $88$ on held-out SWE-rebench-V2 find $0.0\%$ ($0/102$) and $1.1\%$ ($1/88$) false negatives, respectively.

%% file: sections/03_experiments.tex
\section{Experiments}
\label{sec:experiments}

We evaluate \mbox{\sys{}} along four dimensions: (1) consistent performance drops, model separation, and interaction-turn scaling across \mbox{\bench{}} (Section~\ref{sec:rq1_main}); (2) difficulty scaling, ranking reversal, and failure modes across Medium and Hard tiers (Section~\ref{sec:rq3_analysis}); (3) five-level difficulty scaling and failure-mode shifts across three expanded RL corpora (Section~\ref{sec:alpha_calibration}); and (4) reactivating solved tasks to expand trainable GRPO pools (Section~\ref{sec:rq4_rl}).

\subsection{Setup}
\label{sec:exp_setup}

\paragraph{Models.}
On the $64$-task \mbox{\bench{}} benchmark, we evaluate five frontier coding models: \texttt{GPT-6.2-Sol} (Responses API at maximum reasoning effort), \texttt{Qwen4-Max} (hosted API), \texttt{DeepSeek-\allowbreak V4.1-\allowbreak Flash} (\texttt{1017} snapshot), \texttt{GLM-5.3}, and \texttt{Kimi-\allowbreak K3.1-\allowbreak Pro}. For five-level $\alpha$ calibration and GRPO reward-variance evaluation across the three expanded RL corpora, we evaluate \texttt{DeepSeek-\allowbreak V4.1-\allowbreak Flash} (\texttt{1017}) and \texttt{Ling-\allowbreak 3.0-\allowbreak Flash}, an open-weight coding policy representative of on-policy RL base models (evaluation details in Appendix~\ref{app:per_bench}).

\paragraph{Scaffold and Metrics.}
Every rollout runs inside the same minimal bash-and-edit scaffold (\texttt{mini-\allowbreak swe-\allowbreak agent} \citep{yang2024sweagent}) under matched container limits ($4$ vCPUs, $16$\,GiB RAM, $250$-step cap, $3{,}000$--$3{,}600$\,s timeout, zero network access, single-commit Git history; Appendix~\ref{app:per_bench}). For benchmark evaluation, we report end-to-end \textbf{Pass@1} on \mbox{\bench{}} ($64$ pairs) across its four source suites and Medium / Hard tiers, comparing original tasks ($\alpha{=}0$) against expanded tasks ($\alpha{=}1.0$) with non-completed runs counted as unresolved. For RL evaluation, we report \textbf{Pass@4} ($k{=}4$ rollouts per task; larger group-size verification in Appendix~\ref{app:diagnostics}) and within-group binary reward standard deviation $\sigma_r = \sqrt{\hat{p}(1-\hat{p})}$, which governs non-zero advantage signal in GRPO.

\subsection{Benchmark Results}
\label{sec:rq1_main}

\begin{table}[t]
\centering
\scriptsize
\setlength{\tabcolsep}{2.6pt}
\resizebox{\textwidth}{!}{%
\begin{tabular}{@{}lcccccccccccccc@{}}
\toprule
& \multicolumn{2}{c}{\textbf{DeepSWE ($45$)}} & \multicolumn{2}{c}{\textbf{Verified Hard ($9$)}} & \multicolumn{2}{c}{\textbf{SWE-bench Pro ($7$)}} & \multicolumn{2}{c}{\textbf{Multilingual ($3$)}} & \multicolumn{2}{c}{\textbf{Medium ($27$)}} & \multicolumn{2}{c}{\textbf{Hard ($37$)}} & \multicolumn{2}{c}{\textbf{\bench{} ($64$)}} \\
\cmidrule(lr){2-3}\cmidrule(lr){4-5}\cmidrule(lr){6-7}\cmidrule(lr){8-9}\cmidrule(lr){10-11}\cmidrule(lr){12-13}\cmidrule(l){14-15}
\textbf{Model} & \textbf{Orig.} & \textbf{Exp.\ ($\Delta$)} & \textbf{Orig.} & \textbf{Exp.\ ($\Delta$)} & \textbf{Orig.} & \textbf{Exp.\ ($\Delta$)} & \textbf{Orig.} & \textbf{Exp.\ ($\Delta$)} & \textbf{Orig.} & \textbf{Exp.\ ($\Delta$)} & \textbf{Orig.} & \textbf{Exp.\ ($\Delta$)} & \textbf{Orig.} & \textbf{Exp.\ ($\Delta$)} \\
\midrule
\texttt{GPT-6.2-Sol} & \textbf{$53.3$} & \textbf{$42.2$} ($-11.1$) & $44.4$ & $11.1$ ($-33.3$) & $71.4$ & \textbf{$42.9$} ($-28.6$) & \textbf{$33.3$} & $0.0$ ($-33.3$) & \textbf{$51.9$} & $33.3$ ($-18.5$) & \textbf{$54.1$} & \textbf{$37.8$} ($-16.2$) & \textbf{$53.1$} & \textbf{$35.9$} ($-17.2$) \\
\texttt{Qwen4-Max} & $46.7$ & $24.4$ ($-22.2$) & $44.4$ & $33.3$ ($-11.1$) & $71.4$ & $28.6$ ($-42.9$) & \textbf{$33.3$} & $0.0$ ($-33.3$) & $48.1$ & \textbf{$37.0$} ($-11.1$) & $48.6$ & $16.2$ ($-32.4$) & $48.4$ & $25.0$ ($-23.4$) \\
\texttt{DeepSeek-V4.1-Flash} & $48.9$ & $17.8$ ($-31.1$) & \textbf{$66.7$} & $33.3$ ($-33.3$) & $71.4$ & $14.3$ ($-57.1$) & $0.0$ & \textbf{$66.7$} ($+66.7$) & \textbf{$51.9$} & \textbf{$37.0$} ($-14.8$) & $51.4$ & $10.8$ ($-40.5$) & $51.6$ & $21.9$ ($-29.7$) \\
\texttt{GLM-5.3} & $37.8$ & $6.7$ ($-31.1$) & $44.4$ & \textbf{$55.6$} ($+11.1$) & $71.4$ & $0.0$ ($-71.4$) & \textbf{$33.3$} & $0.0$ ($-33.3$) & $44.4$ & $25.9$ ($-18.5$) & $40.5$ & $2.7$ ($-37.8$) & $42.2$ & $12.5$ ($-29.7$) \\
\texttt{Kimi-K3.1-Pro} & $46.7$ & $15.6$ ($-31.1$) & $11.1$ & $0.0$ ($-11.1$) & \textbf{$85.7$} & $14.3$ ($-71.4$) & \textbf{$33.3$} & $0.0$ ($-33.3$) & $44.4$ & $7.4$ ($-37.0$) & $45.9$ & $16.2$ ($-29.7$) & $45.3$ & $12.5$ ($-32.8$) \\
\bottomrule
\end{tabular}%
}
\vspace{2pt}
\caption{\small\textbf{Paired Pass@1 (\%) on Original ($\alpha{=}0$) versus \sys{}-Expanded ($\alpha{=}1.0$) tasks across \bench{} ($64$ multi-file tasks), broken down by source benchmark and by Medium ($150$--$999$ LOC) versus Hard ($\ge 1{,}000$ LOC) tiers.} All five models drop consistently by $-17.2$ to $-32.8$\,pp and separate across a $23.4$\,pp range on \bench{}, widening \texttt{GPT-6.2-Sol}'s first-place lead from $+1.6$ to $+10.9$\,pp ($7.0\times$).}
\label{tab:main_results}
\end{table}

\paragraph{Consistent Performance Drop and Model Separation.}
On the 64 original tasks drawn from challenging splits across four benchmarks, the strongest models are still closely grouped: \texttt{GPT-6.2-Sol} reaches 53.1\%, followed by \texttt{DeepSeek-\allowbreak V4.1-\allowbreak Flash} at 51.6\% and \texttt{Qwen4-Max} at 48.4\% (Table~\ref{tab:main_results}). \texttt{GPT-6.2-Sol} leads the runner-up by only 1.6 points, or one additional solved task (34 vs.\ 33).

Applying \mbox{\sys{}} under the same issue descriptions, test patches, and base Docker environments makes these tasks markedly more separating. Pass@1 drops for all five models, with scores now ranging from 12.5\% to 35.9\%. This widens \texttt{GPT-6.2-Sol}'s lead over the next-best model from 1.6 to 10.9 points (23 vs.\ 16 solved for \texttt{Qwen4-Max}).

The same trend appears within individual source benchmarks. On SWE-bench Pro, for example, \texttt{Kimi-K3.1-Pro} leads on the original tasks but drops sharply after expansion, whereas \texttt{GPT-6.2-Sol} retains a substantially higher solve rate. On DeepSWE, \texttt{GPT-6.2-Sol} also degrades less than the other four models. More broadly, expansion shifts tasks away from uniform success. Across all 64 tasks, the number solved by all five models falls from 10 to 0, while the number solved by one or two models rises from 16 to 31 (Appendix Figure~\ref{fig:specialization_consensus}).

\paragraph{Increased Multi-Step Exploration.}
Expanded tasks shift agents from local edits to multi-file investigation: across strictly paired completed runs on \mbox{\bench{}}, mean interaction turns increase by $1.16\times$--$2.24\times$ across the five models ($83.9\%$ of all $205$ paired runs require more expanded turns), and by $1.10\times$--$2.11\times$ even on task pairs solved in \emph{both} conditions (e.g., $55.5 \to 116.9$ steps on \texttt{Qwen4-Max}), while execution timeouts rise $4.0\times$ from $20$ to $79$ (Appendix Table~\ref{tab:effort_turns} and Figure~\ref{fig:paired_turn_trajectories}).

\subsection{Depth and Failure Analysis}
\label{sec:rq3_analysis}

\begin{figure}[t]
\centering
\includegraphics[width=\textwidth]{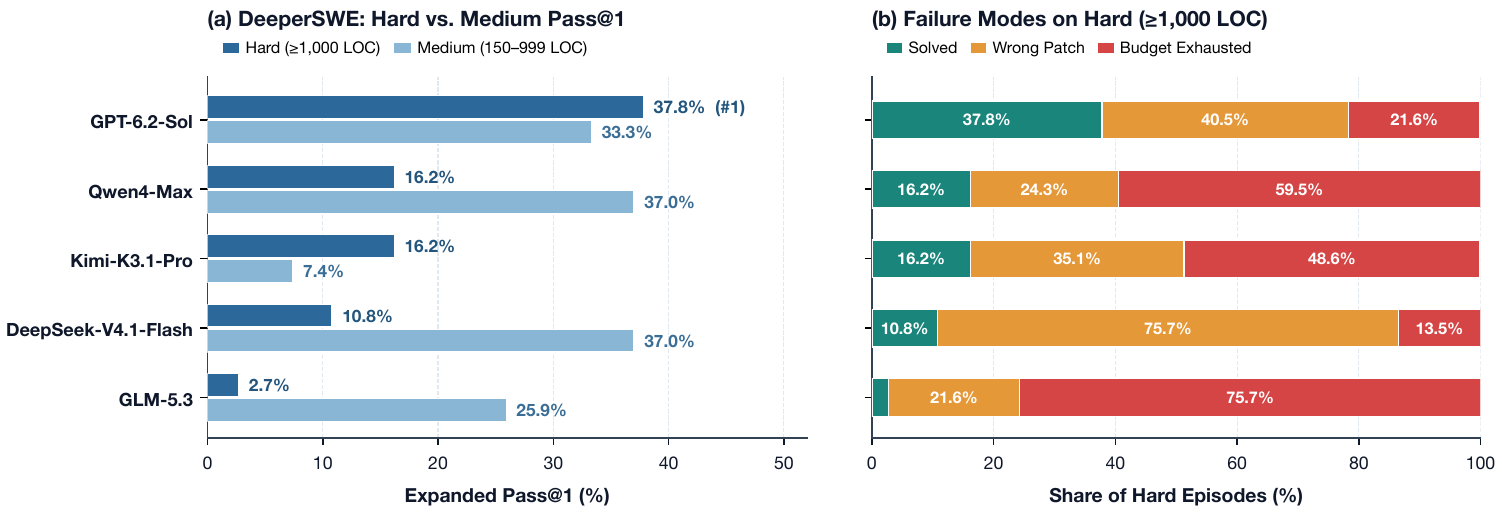}
\vspace{-3pt}
\caption{\small\textbf{Medium versus Hard performance and Hard failure modes on \bench{}.} \textbf{(a)} Splitting \textbf{\bench{}} into \textbf{Medium} ($150$--$999$ removed LOC, $27$ tasks) and \textbf{Hard} ($\ge 1{,}000$ removed LOC, $37$ tasks) reveals steeper degradation and a ranking reversal: \texttt{Qwen4-Max} and \texttt{DeepSeek-V4.1-Flash} tie for \#1 on Medium ($37.0\%$ vs.\ \texttt{GPT-6.2-Sol} at $33.3\%$), whereas \texttt{GPT-6.2-Sol} leads Hard at $37.8\%$ ($+21.6$\,pp ahead of all four other models, $2.7\%$--$16.2\%$). \textbf{(b)} Episode outcome breakdown across the $37$ Hard tasks: failures among the other four models split between $250$-step / $3{,}000$--$3{,}600$\,s budget exhaustion or non-completion (\texttt{GLM-5.3} $75.7\%$, \texttt{Qwen4-Max} $59.5\%$, \texttt{Kimi-K3.1-Pro} $48.6\%$) and in-budget wrong-patch submission (\texttt{DeepSeek-V4.1-Flash} $75.7\%$).}
\label{fig:depth_cliff_notice}
\end{figure}

\paragraph{Ranking Reversal Between Medium and Hard Tiers.}
Partitioning \mbox{\bench{}} into \textbf{Medium} (150--999 removed LOC; 27 tasks) and \textbf{Hard} (at least 1,000 removed LOC; 37 tasks) shows that deeper reconstruction makes the expanded tasks both harder overall and more differentiating (Figure~\ref{fig:depth_cliff_notice}(a)). On the original tasks, the five-model mean Pass@1 is identical across the two tiers at 48.1\%. After expansion, however, the mean falls to 28.1\% on Medium tasks and to 16.8\% on Hard tasks.

The two tiers also differ in how they rank models. On Medium tasks, \texttt{Qwen4-Max} and \texttt{DeepSeek-\allowbreak V4.1-\allowbreak Flash} tie for first at 37.0\% (10/27), ahead of \texttt{GPT-6.2-Sol} at 33.3\% (9/27). On Hard tasks, by contrast, \texttt{GPT-6.2-Sol} reaches 37.8\% (14/37), outperforming all four other models by at least $+21.6$\,pp (2.7\%--16.2\%, 1--6 solved). Because $\ge 1{,}000$-LOC removals require broad cross-module test coverage, $35$ of the $37$ Hard tasks originate from DeepSWE ($10$ of $27$ on Medium), yet even within DeepSWE alone \texttt{GPT-6.2-Sol}'s lead widens substantially from Medium ($6/10$ vs.\ $5/10$) to Hard ($13/35$ vs.\ $6/35$).

\paragraph{Dual Failure Modes on Hard Tasks.}
Decomposing episode outcomes on Hard tasks into \emph{Solved}, \emph{Wrong Patch} (completed within budget but unresolved), and \emph{Budget Exhausted} (hitting the $250$-step cap, $3{,}000$--$3{,}600$\,s timeout, or non-completion; Figure~\ref{fig:depth_cliff_notice}(b), Appendix Table~\ref{tab:cliff_mechanisms}, and Figure~\ref{fig:dual_failure_mechanisms}) reveals two distinct failure patterns among the other four models. \texttt{GLM-5.3} (75.7\%), \texttt{Qwen4-Max} (59.5\%), and \texttt{Kimi-K3.1-Pro} (48.6\%) primarily fail to complete within budget while tracing missing dependencies, whereas \texttt{DeepSeek-\allowbreak V4.1-\allowbreak Flash} finishes within budget on 86.5\% of Hard tasks but submits unresolved patches (75.7\%), compared with 21.6\% non-completion on \texttt{GPT-6.2-Sol}. A controlled breakage-warning prompt experiment on two pre-filter diagnostic cohorts in Appendix~\ref{app:zero_leakage} further shows that explicitly instructing agents to check related modules rescues shallow signature-stub tasks via runtime tracebacks, whereas the other four models show near-zero gain on deep full-deletion DeepSWE tasks.

\subsection{Multi-Level Calibration}
\label{sec:alpha_calibration}

\begin{figure}[t]
\centering
\includegraphics[width=\textwidth]{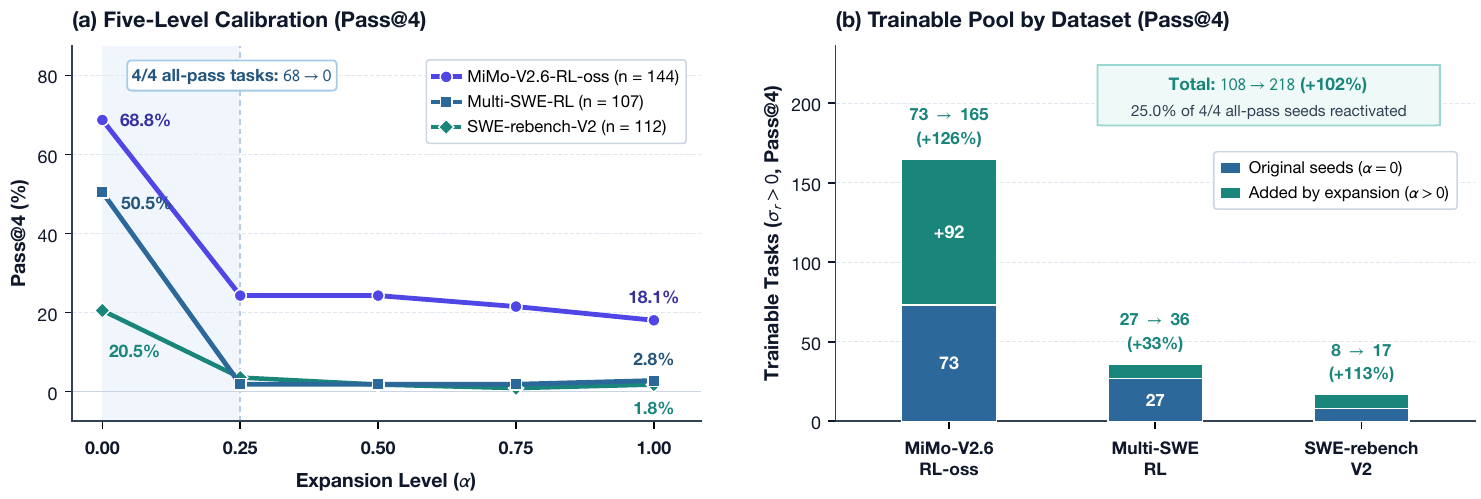}
\vspace{-3pt}
\caption{\small\textbf{Five-level Pass@4 calibration and trainable GRPO pool expansion (\texttt{Ling-3.0-Flash}).} \textbf{(a)} Five-level Pass@4 across the $363$ complete held-out seeds ($N{=}144, 107, 112$), eliminating $100\%$ of $4/4$ all-pass tasks ($68 \to 0$ combined). \textbf{(b)} Trainable tasks with nonzero reward variance ($\sigma_r > 0$, $1$--$3$ passes in $4$ rollouts) across the same $363$ seeds by source dataset, reactivating $25.0\%$ ($17/68$) of $4/4$ all-pass seeds and doubling total trainable instances from $108$ to $218$ ($+102\%$).}
\label{fig:cross_source_calibration}
\end{figure}

\paragraph{Difficulty Curves Across Three RL Corpora.}
Evaluating all five expansion levels, $\alpha \in \{0, 0.25,\allowbreak 0.50,\allowbreak 0.75,\allowbreak 1.0\}$, with $k=4$ complete rollouts per level across the held-out splits of the three expanded training datasets ($363$ complete seeds out of $450$ sampled; Appendix~\ref{app:diagnostics}) shows a consistent overall drop in solve rate as more code is removed (Figure~\ref{fig:cross_source_calibration}(a); per-level LOC statistics and two-model comparisons appear in Appendix Figure~\ref{fig:curriculum_scaling} and Tables~\ref{tab:five_tier_full} and~\ref{tab:five_tier_cross_source}).

On MiMo-V2.6-RL-oss ($N=144$), where average removed code grows from 0 to 487 LOC, \texttt{Ling-\allowbreak 3.0-\allowbreak Flash} degrades steadily across the five levels: Pass@1 falls from 42.7\% to 7.8\%, Pass@4 falls from 68.8\% to 18.1\%, and tasks solved on all four rollouts decline from 26 to 0.

The drop is sharper on Multi-SWE-RL ($N=107$) and SWE-rebench-V2 ($N=112$), where even the first expansion step often turns single-function edits into multi-function coordination. On Multi-SWE-RL, \texttt{Ling-\allowbreak 3.0-\allowbreak Flash} Pass@4 drops from 50.5\% to 1.9\%--2.8\%; on SWE-rebench-V2, it drops from 20.5\% to 0.9\%--3.6\%. In both datasets, tasks solved on all four rollouts fall to zero from $\alpha=0.25$ onward. On the $109$ matched complete seeds of SWE-rebench-V2, \texttt{DeepSeek-\allowbreak V4.1-\allowbreak Flash} degrades less sharply, with Pass@4 dropping from 47.7\% to 21.1\%--25.7\%.

\paragraph{Failure-Mode Shift.}
Categorizing $847$ sampled unresolved $\alpha{=}1.0$ rollouts on held-out SWE-rebench-V2 (Appendix Figure~\ref{fig:search_and_failure}(b)) shows that on weaker \texttt{Ling-3.0-Flash} ($572$ analyzed failures), $51.7\%$ of failures come from \emph{omitted removed helpers} (patching only the surface issue site), followed by cross-function contract mismatches ($21.7\%$) and compile/syntax errors ($16.8\%$). On stronger \texttt{DeepSeek-V4.1-Flash} ($275$ analyzed failures), omitted helpers drop to $37.5\%$ while cross-function contract mismatches ($28.7\%$) and runtime integration errors ($18.2\%$) become primary bottlenecks.

\subsection{RL Pool Scaling}
\label{sec:rl_desaturation_protocol}
\label{sec:rq4_rl}

\paragraph{Doubling Trainable Instances Under Pass@4.}
Across the $363$ held-out seeds with complete four-rollout evaluations spanning all three expanded RL corpora (Figures~\ref{fig:teaser}(b) and~\ref{fig:cross_source_calibration}(b)), $108$ original tasks exhibit nonzero reward variance ($1$ to $3$ passes in $4$ rollouts), while $68$ pass all four rollouts ($\sigma_r{=}0$). Pooling the $1{,}402$ deduplicated expanded variants (keeping the smallest $\alpha$ when consecutive levels yield identical patches within a seed) reactivates $25.0\%$ ($17/68$) of those all-pass seeds alongside $8$ previously zero-pass seeds, increasing unique trainable seeds by $+23.1\%$ ($108 \to 133$) and growing cumulative trainable instances to $168$ ($+55.6\%$) through $\alpha \le 0.50$ and $218$ ($+102\%$) across all five levels: $+126\%$ on MiMo-V2.6-RL-oss ($73 \to 165$), $+33\%$ on Multi-SWE-RL ($27 \to 36$), and $+113\%$ on SWE-rebench-V2 ($8 \to 17$), reusing existing base Docker environments. Additional profiling on the SWE-rebench-V2 training split with a larger GRPO group size ($k{=}8$) confirms the same desaturation and pool-expansion trend (Appendix~\ref{app:diagnostics}).

%% file: sections/04_related_conclusion.tex
\section{Related Work}
\label{sec:related}

\paragraph{Repository-Level Benchmarks.}
SWE-bench \citep{jimenez2024swebench,openai2024verified} established execution-verified evaluation of coding agents \citep{yang2024sweagent,wang2025openhands} on real GitHub pull requests. Subsequent benchmarks mitigated pretraining contamination via rolling post-cutoff collection in SWE-rebench \citep{badertdinov2025swerebench,badertdinov2026swerebenchv2}, expanded language coverage in Multi-SWE-bench \citep{zan2025multiswebench} and SWE-PolyBench \citep{rashid2025swepolybench}, and curated larger feature, enterprise, or domain-specific tasks in SWE-bench Pro \citep{deng2025swebenchpro,dan2026swebenchprov2}, DeepSWE \citep{huang2026deepswe}, FeatureBench \citep{zhou2026featurebench}, and MedSWE-Bench \citep{zhu2026medswebench}, alongside multi-step agent benchmarks in specialized domains \citep{qiao-etal-2026-ehr}. Because commit-mined benchmarks remain bounded by the scope of historical pull requests, comparing localized bug fixes against multi-file tasks normally confounds repository domain, prompt wording, and test design. \mbox{\sys{}} isolates codebase reconstruction depth by evaluating the \emph{exact same} human issue description, test patch, and base Docker environment before and after removing verified supporting functions across seven languages on \mbox{\bench{}} (plus Java in RL dataset expansion).

\paragraph{Synthetic Task Generation.}
To scale beyond historical pull requests, recent methods synthesize new bugs, prompts, or starting states: SWE-smith \citep{yang2025swesmith}, R2E-Gym \citep{jain2025r2egym}, and BugPilot \citep{sonwane2025bugpilot} inject synthetic defects or back-translate commits into LLM-generated issue prompts; SWE-Flow \citep{zhang2025sweflow} and SWE-Nexus \citep{yu2026swenexus} derive implementation tasks and synthesized specifications from runtime test traces; SWE-Residual \citep{li2026sweresidual} evaluates agents from residual states left by failed agent attempts; and Commit0 \citep{zhao2025commit0} and RepoFactory \citep{tian2026repofactory} reformulate repositories into full-repository rebuilds. \mbox{\sys{}} takes an orthogonal approach by expanding existing tasks in-place from clean base commits: retaining original human issue descriptions and developer test patches avoids synthetic prompt generation, while systematically varying test-verified supporting removals across $\alpha \in [0, 1]$ scales across dynamic and statically compiled languages without building new base Docker environments.

\paragraph{RL for Coding Agents.}
Reinforcement learning with verifiable rewards on executable repositories \citep{pan2024swegym,wei2025swerl,jain2025r2egym,wei2025selfplayswerl} and domain-specific agent environments \citep{qiao2026ehrrobustgymbenchmarkingtrainingagents} requires nonzero within-group reward variance ($\sigma_r > 0$) to sustain informative policy gradients \citep{shao2024deepseekmath}. Fixed single-PR datasets lose group-relative training signal when a policy solves all $k$ rollouts or fails all $k$ rollouts in a group ($\hat{p} \in \{0, 1\} \Rightarrow \sigma_r = 0$), whereas off-policy teacher distillation conflates imitation with exploration and self-play test generation risks weak or co-adapted verifiers. \mbox{\sys{}} provides a deterministic, test-verified expansion ratio ($\alpha \in [0, 1]$) that converts solved seed tasks into multi-level training instances with positive reward variance inside existing base containers.

\section{Conclusion}
\label{sec:conclusion}

We presented \textbf{\sys{}}, a deterministic method for expanding localized software engineering tasks into deeper multi-file challenges from a passing reference patch without invoking LLMs, removing test-verified supporting code while preserving the original issue descriptions, test patches, and base Docker environments. This simple transformation makes existing tasks more informative for both evaluation and RL: it produces more discriminative benchmarks and restores reward variation in tasks that would otherwise provide zero within-group GRPO learning signal. Applied to four established benchmarks, \mbox{\sys{}} yields the 64-task multi-file \textbf{\bench{}} benchmark, where frontier models separate more clearly and exhibit a ranking reversal between Medium and Hard tasks. Applied to three open training datasets, it expands 4,504 verified seeds into 20,433 multi-level RL instances across seven languages and doubles the number of trainable instances with nonzero reward variance in sampled evaluations, without requiring new base Docker environment builds. These findings suggest that current software engineering benchmarks often appear saturated because many tasks remain too local. \mbox{\sys{}} offers a practical way to build harder evaluations and richer RL curricula from existing task collections. Our code, benchmark, and expanded RL datasets will be publicly released.

\section*{Limitations}
\label{sec:limitations}

Our method has three main limitations that point to future work. First, task expansion is bounded by the test coverage of the original evaluation test patch $T_{\text{eval}}$: functions not exercised by $T_{\text{eval}}$ are rejected by Equation~\ref{eq:individual_impact}, limiting expansion depth in sparsely tested repositories. Second, in statically compiled languages (Go, Java, and Rust), cross-package type checking often requires signature stubs ($\mu_{\text{sig}}$) rather than full deletion ($\mu_{\text{del}}$) during single-function probing; coordinating multi-symbol or module-level deletion across static build graphs is a promising extension. Third, while this study profiles $\text{Pass@}4$ reward variance and constructs verified multi-level GRPO pools across three open training datasets, running end-to-end multi-round RL training over the expanded RL dataset to measure downstream benchmark gains remains an important next step.

%% file: sections/appendix.tex
\section{Implementation and Dataset Details}
\label{app:details}

\subsection{Algorithm and Manifest}
\label{app:pseudocode}

Box~1 details the deterministic candidate discovery, parallel container probing, joint replay verification, and manifest export workflow of \sys{} for each original task $\tau = (B, I, G, T_{\text{eval}}, \mathcal{E})$.

\begin{tcolorbox}[colback=NavyBlue!3, colframe=NavyBlue!70, title={\small\bfseries\raggedright Box 1 (Algorithm 1): \sys{} Test-Verified Task Expansion}]
\footnotesize
\textbf{Input:} Original task $\tau = (B, I, G, T_{\text{eval}}, \mathcal{E})$, batch size $B_{\text{batch}} \in \{16, 32\}$, patience $P=3$ (or probe cap $B_{\max}$).\\
\textbf{Output:} Expanded base snapshot $B' = B \ominus \mathcal{M}_{\max}$ and manifest encoding hop-ordered subsets $\{\mathcal{M}_\alpha\}_{\alpha \in [0, 1]}$.
\vspace{3pt}
\begin{enumerate}[leftmargin=*,nosep,itemsep=2pt]
  \item \textbf{Reference Verification:} Materialize $R \leftarrow B \oplus G$ and assert $\text{Exec}_{\mathcal{E}}(R, T_{\text{eval}}) = \text{Pass}$.
  \item \textbf{Call-Graph Scoping:} Build static symbol call graph $\mathcal{G}_{\text{code}} = (\mathcal{V}, \mathcal{E}_{\text{call}})$ on $R$. Extract gold seeds $S_G$ from $G$ and test seeds $S_T$ from $T_{\text{eval}}$; collect reachable production functions $\mathcal{V}_{\text{cand}}$ excluding tests and vendor paths.
  \item \textbf{Adaptive Probing Loop:} Initialize $\hat{p}(v) \leftarrow 0.5$ for $v \in \mathcal{V}_{\text{cand}}$, $\mathcal{V}_{\text{hit}} \leftarrow \emptyset$, $\text{no\_hit\_rounds} \leftarrow 0$.
  \item \textbf{While} unprobed candidates remain and $\text{no\_hit\_rounds} < P$:
  \begin{enumerate}[leftmargin=1.4em,nosep,itemsep=1pt]
    \item Dispatch up to $B_{\text{batch}}$ candidates maximizing $\text{Priority}(v) = \hat{p}(v)(1 + |\mathcal{N}_{\text{unprobed}}(v)|)/\hat{c}(v)$, reserving every $4$-th slot for breadth-first exploration across under-sampled files.
    \item For each selected $v$ in parallel containers on clean $R$: apply $\mu_{\text{del}}$ (or $\mu_{\text{sig}}$ when required by static builds or direct test imports) and execute target tests in $T_{\text{eval}}$.
    \item Record outcomes; append verified target failures to $\mathcal{V}_{\text{hit}}$, update neighbor priors $\hat{p}$ via Equation~\ref{eq:beta_prior}, and reset or increment $\text{no\_hit\_rounds}$.
  \end{enumerate}
  \item \textbf{Joint Replay Gate:} Deduplicate nested AST intervals in $\mathcal{V}_{\text{hit}}$ to form $\mathcal{M}_{\max}$. Construct $B' = B \ominus \mathcal{M}_{\max}$ and compute $G' = \text{Diff}(B', R)$ directly against $R$. Evaluate $B'$ and $B' \oplus G'$ on the full official grader under an exclusive lock, downgrading compile-breaking $\mu_{\text{del}}$ entries to $\mu_{\text{sig}}$ (or pruning incompatible functions) until $0$ unexecuted placeholders remain and $B' \oplus G'$ passes $100\%$ of $T_{\text{eval}}$ (Equation~\ref{eq:exact_replay}).
  \item \textbf{Return} $B'$, $\mathcal{M}_{\max}$, and the hop-ordered manifest (\texttt{manifest.json}) supporting $\mathcal{M}_\alpha$ instantiation for any $\alpha \in [0, 1]$ reusing base image $\mathcal{E}$.
\end{enumerate}
\end{tcolorbox}

\paragraph{Manifest Schema and Multi-Level $\alpha$ Instantiation.}
Once $\mathcal{M}_{\max}$ passes full container verification at $\alpha{=}1.0$, \sys{} exports a JSON manifest (\texttt{manifest.json}) recording the original \texttt{base\_commit} and the hop-ordered array \texttt{ordered\_picks}. Each entry specifies the symbol identifier (\texttt{symbol\_id}), relative source path (\texttt{path}), exact line span (\texttt{start\_line}, \texttt{end\_line}), verified removal operator (\texttt{mode} $\in \{\mu_{\text{del}}, \mu_{\text{sig}}\}$), call-graph hop distance from $S_G \cup S_T$ (\texttt{hop\_distance}, when statically resolved), non-comment/non-docstring code line count (\texttt{effective\_deleted\_lines}), and triggered test target or suite identifier (\texttt{target\_failures}). Given target ratio $\alpha \in (0, 1]$ (Equation~\ref{eq:curriculum}), the slice builder selects prefix $k = \max(1, \lceil \alpha |\mathcal{M}_{\max}| \rceil)$ on SWE-rebench-V2 (and $\max(1, \text{round}(\alpha |\mathcal{M}_{\max}|))$ on MiMo-V2.6-RL-oss and Multi-SWE-RL), deduplicates consecutive $\alpha$ levels that map to the same $k$ (producing the $20{,}433$ distinct-prefix multi-level instances in Table~\ref{tab:suite_overview}; within-seed patch-hash deduplication is additionally applied when pooling evaluated rollouts in Section~\ref{sec:rq4_rl}), and reconstructs $B'_\alpha$ and $G'_\alpha$ directly from the $\alpha{=}1.0$-verified non-overlapping edits while reusing the base Docker environment.

\subsection{Language Adapters}
\label{app:profiles}

\sys{} uses two operator-selection profiles for benchmark evaluation and multi-language RL dataset expansion, backed by AST adapters across all supported languages (Table~\ref{tab:lang_adapters}):
\begin{itemize}[leftmargin=*,nosep,topsep=3pt]
  \item \textbf{Full-Deletion-First Profile (Benchmark Construction):} Attempts full deletion ($\mu_{\text{del}}$) across all languages first and falls back to signature stubs ($\mu_{\text{sig}}$) only when $T_{\text{eval}}$ directly imports the symbol or $\mu_{\text{del}}$ breaks static compilation or test collection. Applied across \bench{} ($91.7\%$ $\mu_{\text{del}}$ overall: $92.5\%$ on DeepSWE, $96.9\%$ on SWE-bench Multilingual, $65.8\%$ on SWE-bench Verified Hard, and $62.3\%$ on SWE-bench Pro).
  \item \textbf{Compiler-Compatible Profile (Large-Scale RL Expansion):} Applies signature stubs ($\mu_{\text{sig}}$) directly on statically compiled languages (Go, Java, Rust, TypeScript) while keeping full deletion ($\mu_{\text{del}}$) as default on dynamic Python ($72.8\%$ $\mu_{\text{del}}$ across $471$ Python tasks in SWE-rebench-V2; $93.6\%$ of MiMo-V2.6-RL-oss Python seeds contain $\mu_{\text{del}}$). Language adapters automatically resolve compiler warnings introduced by body removal, achieving high joint multi-function replay pass rates across the expanded RL datasets.
\end{itemize}

\begin{table}[t]
\centering
\scriptsize
\setlength{\tabcolsep}{3.8pt}
\resizebox{\textwidth}{!}{%
\begin{tabular}{@{}lllll@{}}
\toprule
\textbf{Language} & \textbf{AST / Graph Extractor} & \textbf{Target Function Nodes} & \textbf{Signature Stub ($\mu_{\text{sig}}$) Body} & \textbf{Compiler Compatibility Rules} \\
\midrule
Python & \texttt{ast} + \texttt{tokenize} + SCIP & \texttt{FunctionDef}, \texttt{AsyncFunctionDef} & \texttt{raise NotImplementedError} & Preserves decorators; strips docstrings from $\mu_{\text{sig}}$ \\
Go & Tree-sitter / \texttt{code2graph} & \texttt{function\_declaration}, \texttt{method\_decl.} & \texttt{\{ panic("unimplemented") \}} & Rewrites unused imports to blank \texttt{\_ "pkg"} \\
TypeScript & Tree-sitter (\texttt{ts}/\texttt{tsx}) & \texttt{function\_decl.}, \texttt{method\_definition} & \texttt{\{ void [args]; throw new Error(...); \}} & Emits \texttt{void [p1,...]} to satisfy \texttt{noUnusedParameters} (\texttt{TS6133}) \\
JavaScript & Tree-sitter (\texttt{js}/\texttt{jsx}) & \texttt{function\_decl.}, \texttt{generator\_fn}, \texttt{method} & \texttt{\{ throw new Error("unimplemented"); \}} & Preserves \texttt{async}/\texttt{*} modifiers and export bindings \\
Rust & Tree-sitter (\texttt{rust}) & \texttt{function\_item} (free, \texttt{impl}, \texttt{trait}) & \texttt{\{ unimplemented!() \}} & Diverging macro \texttt{!} type-checks any return/lifetime signature \\
PHP & Tree-sitter (\texttt{php}) & \texttt{function\_definition}, \texttt{method\_decl.} & \texttt{\{ throw new LogicException(...); \}} & Preserves visibility, by-ref \texttt{\&}, and nullable return types \\
Ruby & Tree-sitter (\texttt{ruby}) & \texttt{method}, \texttt{singleton\_method} & \texttt{raise NotImplementedError} & Preserves module/class nesting and visibility scope \\
Java & Pure-Python brace/AST & Class/interface methods & \texttt{\{ throw new UnsupportedOperationException(...); \}} & Skips abstract/interface \texttt{;} headers; unchecked exception needs $0$ imports \\
\bottomrule
\end{tabular}%
}
\vspace{2pt}
\caption{\textbf{AST extraction and removal-operator adapters across supported languages.} Removed LOC counts only non-whitespace, non-comment, non-docstring code lines across every language.}
\label{tab:lang_adapters}
\end{table}

\subsection{Probe Scheduling and Throughput}
\label{app:concurrency}

Table~\ref{tab:ablation_search} reports counterfactual probe-scheduling and stub-fallback ablations across $3{,}776$ real container executions ($42$ Python tasks; Section~\ref{sec:pipeline_ablations}). To scale candidate probing across thousands of repositories without host out-of-memory failures or timing flakiness, we stagger container launches under a shared memory pool ($4$ vCPUs, $8$\,GiB cap per probe container, automatic concurrency halving on cgroup OOM) while reserving an exclusive lock for final joint replay verification. Table~\ref{tab:concurrency} reports calibration on \texttt{cockroachdb/pebble} ($103$ official test items per probe), achieving a $3.0\times$--$6.4\times$ wall-clock speedup ($4.6\times$--$6.4\times$ at $8$--$16$ workers) with $99.94\%$--$100.0\%$ test-outcome agreement against serial runs.

\begin{table}[tbp]
\centering
\scriptsize
\setlength{\tabcolsep}{4.6pt}
\resizebox{\textwidth}{!}{%
\begin{tabular}{@{}lccccc@{}}
\toprule
\textbf{Discovery / Removal Variant ($3{,}776$ Probes, $n{=}42$)} & \textbf{Hit Rate@32 (\%)} & \textbf{Hit Rate@64 (\%)} & \textbf{Hits@64} & \textbf{Yield@64 (\%)} & \textbf{Hit LOC@64} \\
\midrule
Random Within Scoped Pool ($50$-seed mean) & $8.2$ & $8.3$ & $5.33$ & $73.0$ & $102.8$ \\
Same-File / Directory Heuristic (No Graph) & \textbf{$12.8$} & \textbf{$9.8$} & \textbf{$6.26$} & $71.4$ & $114.9$ \\
Dual-Seed Graph + Static BFS Order & $7.4$ & $8.3$ & $5.31$ & \textbf{$73.8$} & $119.8$ \\
\sys{} w/o Signature Stub ($\mu_{\text{del}}$ Only) & $1.9$ & $4.0$ & $2.57$ & $31.0$ & $70.7$ \\
\midrule
\textbf{\sys{} (Adaptive Neighborhood Probing)} & $8.6$ & $9.1$ & $5.83$ & \textbf{$73.8$} & \textbf{$120.0$} \\
\bottomrule
\end{tabular}%
}
\vspace{2pt}
\caption{\textbf{Counterfactual probe-scheduling and signature-stub ablation across $3{,}776$ real container executions ($42$ Python tasks).} Adaptive neighborhood feedback improves early hit rate by $+16.2\%$ relatively ($+1.2$\,pp, $8.6\%$ vs.\ $7.4\%$) over static BFS while discovering cross-file dependency chains missed by same-file heuristics; dropping signature stubs ($\mu_{\text{sig}}$) cuts task yield by more than half.}
\label{tab:ablation_search}
\end{table}

\begin{table}[tbp]
\centering
\scriptsize
\setlength{\tabcolsep}{6.5pt}
\begin{tabular}{@{}ccccc@{}}
\toprule
\textbf{Probe Concurrency} & \textbf{Serial Sum Time (s)} & \textbf{Parallel Wall-Clock (s)} & \textbf{Throughput (probes/min)} & \textbf{Outcome Agreement vs.\ Serial} \\
\midrule
$4$-way parallel & $336.6$ & $112.8$ & $2.13$ & $4/4$ probes ($412/412$ tests, $100.0\%$) \\
$8$-way parallel & $677.2$ & $148.1$ & $3.24$ & $8/8$ probes ($824/824$ tests, $100.0\%$) \\
$16$-way parallel & $1{,}304.0$ & $205.2$ & $4.68$ & $15/16$ probes ($1{,}647/1{,}648$ tests, $99.94\%$) \\
\bottomrule
\end{tabular}
\vspace{2pt}
\caption{\textbf{Parallel container probing calibration on \texttt{cockroachdb/pebble}.}}
\label{tab:concurrency}
\end{table}

\subsection{Dataset Breakdowns}
\label{app:dataset_breakdowns}

\paragraph{Original Seed Selection for \bench{}.}
To ground evaluation in challenging engineering tasks rather than trivial edits, candidate seeds originate from difficult subsets of four established benchmarks constructed prior to our five-model comparison: (1) multi-module feature and maintenance tasks from \textbf{DeepSWE} \citep{huang2026deepswe}; (2) tasks in \textbf{SWE-bench Verified} annotated with $\ge 1$-hour human estimated resolution time (\texttt{1--4 hours} and \texttt{>4 hours}) \citep{openai2024verified}; (3) repository-stratified multi-language enterprise tasks from \textbf{SWE-bench Pro} (v2 release \citep{deng2025swebenchpro,dan2026swebenchprov2}); and (4) non-Java multi-language tasks from \textbf{SWE-bench~Multilingual} \citep{yang2025swesmith} (Java is evaluated at scale on $621$ tasks in Multi-SWE-RL; prior candidate-pool curation on DeepSWE and Multilingual drew on earlier baseline difficulty splits). From the resulting $122$ offline-verified candidate pairs, a task enters the $64$-task \textbf{\bench{}} benchmark strictly via two deterministic structural criteria---at least $3$ modified source files and at least $150$ removed lines of code after passing offline oracle and joint replay verification (Equation~\ref{eq:exact_replay})---without using the five evaluated models' scores.

\paragraph{Seed Selection for RL Dataset Expansion.}
For RL dataset expansion, we select executable seed tasks from three open training datasets under explicit non-triviality and offline oracle-verification criteria: (1) \textbf{SWE-rebench-V2} \citep{badertdinov2026swerebenchv2} is a general-purpose SWE training corpus supporting both SFT and RL; we filter for all $2{,}329$ candidate tasks whose reference gold patch exceeds $200$ lines ($>200$ LOC), retain the $2{,}000$ tasks whose unmodified containers deterministically pass $100\%$ of $T_{\text{eval}}$ under $R = B \oplus G$ offline, and obtain $1{,}457$ verified multi-level seeds ($72.9\%$ of oracle-verified tasks, $5{,}799$ prefix-deduplicated instances; partitioned strictly by repository into a $1{,}261$-seed / $5{,}088$-instance training split and a $150$-seed / $711$-instance held-out split, with $46$ sibling seeds from held-out repositories excluded from training; Table~\ref{tab:rl_pool_stats}); (2) \textbf{Multi-SWE-RL} \citep{zan2025multiswebench} contributes $1{,}981$ oracle-verified tasks across Go, Java, JavaScript, and TypeScript, yielding $1{,}788$ verified seeds ($90.3\%$, $8{,}913$ prefix-deduplicated instances, with $150$ seeds held out by task ID; Table~\ref{tab:cross_source_lang_breakdown}); and (3) \textbf{MiMo-V2.6-RL-oss} \citep{xiaomi2026mimo} provides executable tests without human gold patches, from which we retain $1{,}522$ tasks with an oracle-passing agent rollout $G$ (\texttt{DeepSeek-V4.1-Flash} $\cup$ \texttt{GLM-5.3-Flash}) and obtain $1{,}259$ verified seeds ($82.7\%$, $5{,}721$ prefix-deduplicated instances; $5{,}425$ distinct patch hashes including $150$ seeds held out by task ID).

\begin{figure}[tp]
\centering
\includegraphics[width=\textwidth]{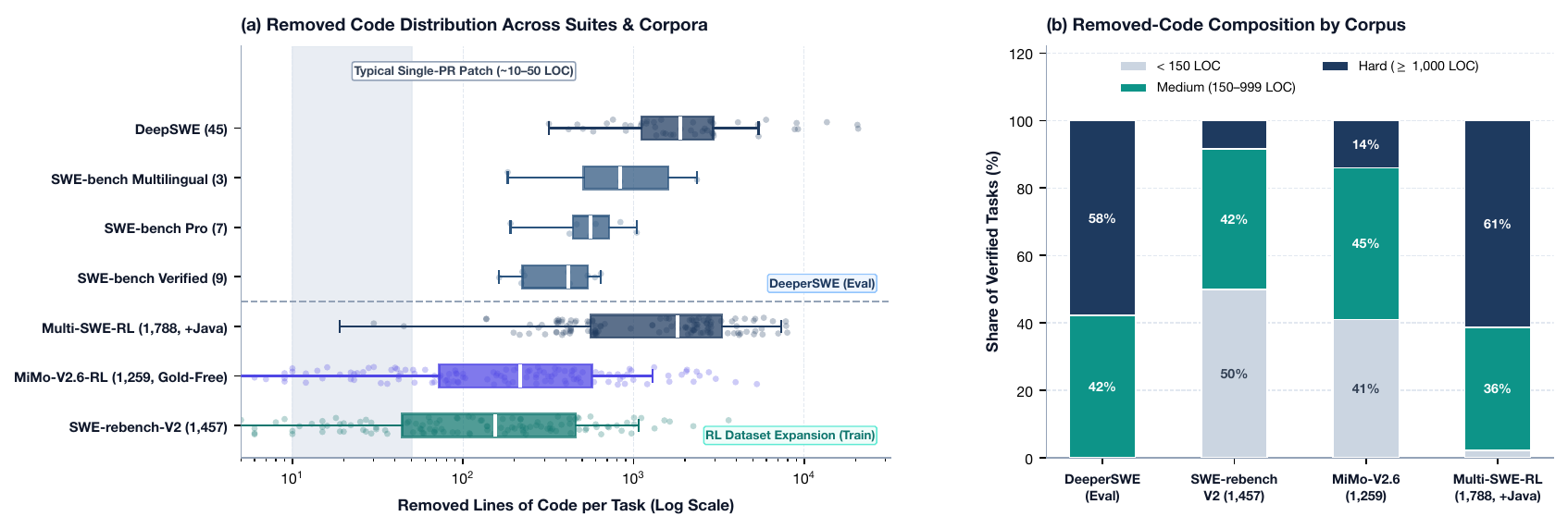}
\vspace{2pt}
\caption{\textbf{Removed code distribution across \bench{} and expanded RL corpora.} \textbf{(a)} Task-level removed lines (log-scale box-and-strip plot) across the four source subsets of \bench{} ($64$ tasks) and three expanded RL corpora ($4{,}504$ seeds), compared against typical single-PR patches ($\sim 10$--$50$ LOC). \textbf{(b)} Removed-code composition across $<150$ LOC, \textbf{Medium} ($150$--$999$ LOC), and \textbf{Hard} ($\ge 1{,}000$ LOC) tiers.}
\label{fig:horizon_complexity}
\end{figure}

Tables~\ref{tab:benchmark_stats} and~\ref{tab:rl_pool_stats} report complete per-source and per-language structural statistics for the $64$-task \bench{} benchmark and the $1{,}457$-seed SWE-rebench-V2 expansion (complementing Table~\ref{tab:suite_overview} in Section~\ref{sec:construction_funnel} and the MiMo-V2.6-RL-oss and Multi-SWE-RL breakdowns in Table~\ref{tab:cross_source_lang_breakdown}). Figure~\ref{fig:horizon_complexity} plots the task-level removed-line distributions across source benchmarks and expanded RL corpora.

\begin{table}[tbp]
\centering
\scriptsize
\setlength{\tabcolsep}{3.8pt}
\resizebox{\textwidth}{!}{%
\begin{tabular}{@{}lcccccccc@{}}
\toprule
\textbf{Suite / Language} & \textbf{\# Pairs} & \textbf{\# Repos} & \textbf{Files (Mean / Med.)} & \textbf{Removed Funcs} & \textbf{Full-Del ($\mu_{\text{del}}$)} & \textbf{Sig-Stub ($\mu_{\text{sig}}$)} & \textbf{Total Removed LOC} & \textbf{Mean / Med.\ LOC} \\
\midrule
\multicolumn{9}{@{}l}{\emph{By Source Benchmark}} \\
DeepSWE \citep{huang2026deepswe} & $45$ & $38$ & $38.6$ / $21$ & $9{,}390$ & $8{,}686$ ($92.5\%$) & $704$ ($7.5\%$) & $159{,}423$ & $3{,}542.7$ / $1{,}887$ \\
SWE-bench Verified Hard ($\ge$1h)$^\dagger$ & $9$ & $5$ & $9.6$ / $7$ & $193$ & $127$ ($65.8\%$) & $66$ ($34.2\%$) & $3{,}445$ & $382.8$ / $413$ \\
SWE-bench Pro (v2) \citep{dan2026swebenchprov2} & $7$ & $5$ & $7.9$ / $8$ & $146$ & $91$ ($62.3\%$) & $55$ ($37.7\%$) & $4{,}112$ & $587.4$ / $556$ \\
SWE-bench Multilingual \citep{yang2025swesmith} & $3$ & $3$ & $10.0$ / $12$ & $256$ & $248$ ($96.9\%$) & $8$ ($3.1\%$) & $3{,}372$ & $1{,}124.0$ / $836$ \\
\midrule
\multicolumn{9}{@{}l}{\emph{By Programming Language}} \\
Python & $25$ & $19$ & $16.6$ / $13$ & $2{,}268$ & $1{,}945$ ($85.8\%$) & $323$ ($14.2\%$) & $36{,}234$ & $1{,}449.4$ / $757$ \\
TypeScript & $20$ & $14$ & $27.6$ / $19$ & $1{,}939$ & $1{,}751$ ($90.3\%$) & $188$ ($9.7\%$) & $34{,}391$ & $1{,}719.5$ / $1{,}108.5$ \\
Go & $8$ & $8$ & $24.1$ / $15.5$ & $2{,}961$ & $2{,}751$ ($92.9\%$) & $210$ ($7.1\%$) & $62{,}944$ & $7{,}868.0$ / $4{,}410.5$ \\
JavaScript & $4$ & $3$ & $29.2$ / $22.5$ & $517$ & $501$ ($96.9\%$) & $16$ ($3.1\%$) & $8{,}186$ & $2{,}046.5$ / $1{,}601$ \\
Rust & $4$ & $4$ & $149.5$ / $60.5$ & $2{,}044$ & $1{,}956$ ($95.7\%$) & $88$ ($4.3\%$) & $25{,}225$ & $6{,}306.2$ / $5{,}660.5$ \\
PHP & $2$ & $2$ & $8.0$ / $8$ & $125$ & $120$ ($96.0\%$) & $5$ ($4.0\%$) & $2{,}536$ & $1{,}268.0$ / $1{,}268$ \\
Ruby & $1$ & $1$ & $14.0$ / $14$ & $131$ & $128$ ($97.7\%$) & $3$ ($2.3\%$) & $836$ & $836.0$ / $836$ \\
\midrule
\textbf{\bench{} Total / Avg.} & \textbf{$64$} & \textbf{$51$} & \textbf{$29.8$ / $14.5$} & \textbf{$9{,}985$} & \textbf{$9{,}152$ ($91.7\%$)} & \textbf{$833$ ($8.3\%$)} & \textbf{$170{,}352$} & \textbf{$2{,}661.8$ / $1{,}256.5$} \\
\bottomrule
\end{tabular}%
}
\vspace{2pt}
\caption{\textbf{Per-source and per-language structural statistics of \bench{} ($64$ multi-file tasks with $\ge 3$ modified source files and $\ge 150$ removed LOC across $51$ repositories and $7$ languages).} $^\dagger$Verified Hard uses breadth-first call-graph expansion; adaptive probing across the remaining $55$ tasks averages $558.8$ container probes per task.}
\label{tab:benchmark_stats}
\end{table}

\begin{table}[tbp]
\centering
\scriptsize
\setlength{\tabcolsep}{4.2pt}
\resizebox{\textwidth}{!}{%
\begin{tabular}{@{}lccccccc@{}}
\toprule
\textbf{Language} & \textbf{Verified / Raw (\%)} & \textbf{Removed Funcs} & \textbf{Full-Del ($\mu_{\text{del}}$)} & \textbf{Sig-Stub ($\mu_{\text{sig}}$)} & \textbf{Total Removed LOC} & \textbf{Mean / Med.\ LOC} & \textbf{Max LOC} \\
\midrule
Go & $556 / 723$ ($76.9\%$) & $5{,}333$ & $48$ ($0.9\%$) & $5{,}285$ ($99.1\%$) & $220{,}764$ & $397.1$ / $198.5$ & $5{,}890$ \\
Python & $471 / 751$ ($62.7\%$) & $8{,}158$ & $5{,}935$ ($72.8\%$) & $2{,}223$ ($27.2\%$) & $207{,}468$ & $440.5$ / $202.0$ & $4{,}786$ \\
TypeScript & $289 / 473$ ($61.1\%$) & $1{,}955$ & $393$ ($20.1\%$) & $1{,}562$ ($79.9\%$) & $88{,}641$ & $306.7$ / $73.0$ & $21{,}128$ \\
JavaScript & $105 / 282$ ($37.2\%$) & $738$ & $81$ ($11.0\%$) & $657$ ($89.0\%$) & $17{,}044$ & $162.3$ / $60.0$ & $1{,}237$ \\
Rust & $22 / 29$ ($75.9\%$) & $322$ & $0$ ($0.0\%$) & $322$ ($100.0\%$) & $13{,}857$ & $629.9$ / $458.0$ & $3{,}133$ \\
PHP & $14 / 50$ ($28.0\%$) & $129$ & $62$ ($48.1\%$) & $67$ ($51.9\%$) & $3{,}301$ & $235.8$ / $224.0$ & $587$ \\
\midrule
\textbf{SWE-rebench-V2 Total$^*$} & \textbf{$1{,}457 / 2{,}329$ ($62.6\%$)} & \textbf{$16{,}635$} & \textbf{$6{,}519$ ($39.2\%$)} & \textbf{$10{,}116$ ($60.8\%$)} & \textbf{$551{,}075$} & \textbf{$378.2$ / $154.0$} & \textbf{$21{,}128$} \\
\bottomrule
\end{tabular}%
}
\vspace{2pt}
\caption{\textbf{Per-language statistics of expanded SWE-rebench-V2 ($1{,}457$ verified seeds instantiated into $5{,}799$ five-level RL instances across $6$ languages).} $^*$Raw candidates comprise the $2{,}329$ tasks in SWE-rebench-V2 with $>200$-line reference gold patches, yielding $2{,}000$ offline oracle-verified tasks and a $72.9\%$ ($1{,}457 / 2{,}000$) multi-level expansion yield.}
\label{tab:rl_pool_stats}
\end{table}

\section{Specification Audit Protocol}
\label{app:audit}

\subsection{Verification Boundary}

During primary assertion-level specification auditing on our evaluation benchmark suites (Section~\ref{sec:fairness_audit}), the review harness exposes read-only lookup tools (\texttt{read\_public} and \texttt{search\_public}) restricted to the solver-visible context boundary: the unmodified issue description $I$ (\texttt{instruction.md}), the expanded repository $B'$, the evaluated agent's submitted patch (\texttt{solver.patch}), and the failing assertion traceback---never the reference gold patch $G$ or full repair patch $G'$. For each failed test case, the auditor reconstructs (1) the behavioral contract inferable from $I$, visible docstrings, type signatures, callers, and pre-existing tests in $B'$, and (2) the actual runtime output or exception produced by the agent's patch.

A deterministic validation gate (\texttt{submit\_review}) rejects any primary audit submission unless three conditions hold:
\begin{enumerate}[leftmargin=*,nosep,topsep=2pt]
  \item \textbf{Complete Case Coverage:} $100\%$ of failed assertion IDs in the batch receive an explicit classification (\texttt{solution\_failure} vs.\ \texttt{false\_negative}).
  \item \textbf{Verified Citations:} Every verdict attaches $1$--$3$ structured citations \texttt{\{"path", "line", "quote"\}} referencing lines in $I$, $B'$, or \texttt{solver.patch}.
  \item \textbf{Public Proof for False Negatives:} A \texttt{false\_negative} verdict is accepted only if cited public evidence shows that the agent's behavior satisfies documented and typed contracts while the failing assertion enforces an unstated private implementation choice.
\end{enumerate}

\subsection{Calibration and Examples}

\paragraph{Calibration and Audit Summary.}
On a $342$-assertion parameterized calibration subset (\texttt{python-\allowbreak dateutil}), two independent auditor models (\texttt{GPT-6.1} and \texttt{DeepSeek-\allowbreak V4.1-\allowbreak Flash}) achieved \textbf{$100.0\%$ inter-auditor agreement} ($342/342$ identical verdicts). Across all $12{,}550$ audited assertion failures on the $55$ non-Verified-Hard tasks of \bench{} ($0$ pending; $13{,}002$ assertions with $90.1\%$ \texttt{solution\_\allowbreak failure}s on the broader $96$-pair pre-filter snapshot), $89.8\%$ ($11{,}272/\allowbreak 12{,}550$) are verified \texttt{solution\_\allowbreak failure}s from inferable public requirements, while the remaining $10.2\%$ ($1{,}278$ assertions across $8$ tasks: $1{,}268$ from one parameterized Go test suite in \texttt{expr-\allowbreak try-\allowbreak catch-\allowbreak errors} and $10$ assertions, $<0.3\%$, across the other $63$ tasks) are excluded in clean benchmark scoring. In two supplementary sampled audits where packet reviewers also received removal and evaluation-test patches ($102$ classified cases across $11$ accepted packets on the $30$-task Verified Hard cohort, and $88$ classified cases across $25$ accepted packets on held-out SWE-rebench-V2), reviewers flagged $0/102$ ($0.0\%$) and $1/88$ ($1.1\%$) cases as false negatives, respectively. Box~2 illustrates two \texttt{solution\_\allowbreak failure} audit records across Python and TypeScript.

\begin{tcolorbox}[colback=NavyBlue!2, colframe=NavyBlue!65, title={\small\bfseries\raggedright Box 2: Representative \texttt{solution\_failure} Audit Records}]
\scriptsize
\textbf{1. Algebraic Identity Contract (\texttt{sympy\_\_sympy-17630 :: test\_zero\_matrix\_add}, Python, Verified Hard Cohort):}
\begin{itemize}[leftmargin=1.3em,nosep,topsep=1pt]
  \item \textbf{Observed Failure:} \texttt{AssertionError} at \texttt{assert Add(ZeroMatrix(2, 2), ZeroMatrix(2, 2)) == ZeroMatrix(2, 2)}; agent patch returns \texttt{2*ZeroMatrix(2, 2)}.
  \item \textbf{Evidence Citations:} (i) \texttt{instruction.md:63}: \emph{``This seems to be caused by the fact that the zeros in \texttt{b.\_blockmul(b)} are not \texttt{ZeroMatrix} but \texttt{Zero}''}; (ii) \texttt{solver.patch:6}: agent modified only \texttt{BlockMatrix.\_blockmul} via a local zero replacement without restoring \texttt{ZeroMatrix} additive identity simplification under core \texttt{Add}.
  \item \textbf{Audit Verdict:} \textbf{\texttt{solution\_failure}} (agent applied a local workaround violating the algebraic identity stated in the issue).
\end{itemize}
\vspace{3pt}
\hrule
\vspace{3pt}
\textbf{2. Cross-Wrapper CLI Option Contract (\texttt{dahlia/optique :: conditionalOption}, TypeScript, \bench{}):}
\begin{itemize}[leftmargin=1.3em,nosep,topsep=1pt]
  \item \textbf{Observed Failure:} Conditional parser fails when \texttt{dependsOn} references an option wrapped in \texttt{withDefault(...)} or hides inactive dependent flags during usage-term help rendering.
  \item \textbf{Evidence Citations:} (i) \texttt{instruction.md} (\texttt{dependsOn} / \texttt{conditionalOption} specification requiring wrapper-transparent option resolution); (ii) \texttt{packages/core/src/primitives.ts} and \texttt{packages/core/src/usage.ts} in $B'$ (typed combinator and usage-term visibility contracts; $88/88 = 100.0\%$ failed assertions verified against public contracts).
  \item \textbf{Audit Verdict:} \textbf{\texttt{solution\_failure}} (retained in official scoring; surface check omitted wrapper unwrapping and usage-term propagation).
\end{itemize}
\end{tcolorbox}

\section{Packaging and Prompt Controls}
\label{app:zero_leakage}

\subsection{Container Packaging}

As shown in Section~\ref{sec:pipeline_ablations}, committing removal patches on top of base commit $B$ leaves removed code accessible via \texttt{git log} or \texttt{git show HEAD\textasciitilde{}1}, inflating Pass@1 by $+10.0$\,pp on Verified Hard across both \texttt{Qwen4-Max} ($60.0\% \to 50.0\%$) and \texttt{DeepSeek-V4.1-Flash} ($50.0\% \to 40.0\%$). Every container in \bench{} and the expanded RL datasets therefore enforces four packaging rules:
\begin{enumerate}[leftmargin=*,nosep,topsep=3pt]
  \item \textbf{Single-Commit Git Reset:} Removal patches are applied cleanly against $B$, followed immediately by deleting \texttt{.git} and initializing a single root commit (\texttt{rm -rf .git \&\& git init -q \&\& git add -A \&\& git commit -qm 'Initial commit'}) under neutral author metadata, leaving zero parent commits or reflogs.
  \item \textbf{Dynamic Root Grading:} Evaluation scripts resolve \texttt{BASE\_COMMIT} dynamically from the single root commit (\texttt{git rev-list -\/-max-parents=0 HEAD}) and invoke the native test-log grader directly.
  \item \textbf{Grader Runtime Isolation:} Test-grading scripts and grader runtime environments are isolated outside the agent's working directory and \texttt{PATH}.
  \item \textbf{Zero Network Access:} All agent rollouts execute under strict network isolation (\texttt{no-egress.\allowbreak invalid}), preventing external lookups or package downloads.
\end{enumerate}

\subsection{Breakage-Warning Control}

To test whether agents fail expanded tasks merely because they assume surrounding code is intact and stop testing early, we conduct a four-condition prompt control across two verified single-and-multi-file task cohorts constructed prior to the $\ge 3$-file \bench{} filter: \textbf{SWE-bench Verified Hard} ($30$ verified pairs, $233$ mean removed LOC, $41.2\%$ signature stubs $\mu_{\text{sig}}$) and \textbf{DeepSWE} ($51$ verified pairs, $3{,}133$ mean removed LOC, $92.3\%$ full deletion $\mu_{\text{del}}$). Box~3 displays the exact prompt template appended identically to both unmodified original tasks (\texttt{Orig+W}) and expanded tasks (\texttt{Exp+W}) without naming which files or functions were removed, and Table~\ref{tab:notice_ablation} reports Pass@1 across all four conditions.

\begin{tcolorbox}[colback=NavyBlue!2, colframe=NavyBlue!65, title={\small\bfseries\raggedright Box 3: Breakage-Warning Prompt Template (\texttt{Orig+W} and \texttt{Exp+W})}]
\footnotesize
\texttt{<Original unmodified GitHub issue description $I$>}\\[4pt]
\texttt{Note: Some functionality on this branch is currently not working, so when fixing or adding functionality, also check the related existing behavior.}
\end{tcolorbox}

\begin{table}[bp]
\centering
\scriptsize
\setlength{\tabcolsep}{2.7pt}
\resizebox{\textwidth}{!}{%
\begin{tabular}{@{}lcccccccccccc@{}}
\toprule
& \multicolumn{6}{c}{\textbf{Verified Hard ($30$ tasks, $233$ mean LOC, $58.8\%$ $\mu_{\text{del}}$)}} & \multicolumn{6}{c}{\textbf{DeepSWE ($51$ tasks, $3{,}133$ mean LOC, $92.3\%$ $\mu_{\text{del}}$)}} \\
\cmidrule(lr){2-7}\cmidrule(l){8-13}
\textbf{Model} & \textbf{Orig} & \textbf{Orig+W} & \textbf{Exp} & \textbf{Exp+W} & \textbf{$\Delta_{\text{warn}}$} & \textbf{$\Delta_{\text{gap|W}}$} & \textbf{Orig} & \textbf{Orig+W} & \textbf{Exp} & \textbf{Exp+W} & \textbf{$\Delta_{\text{warn}}$} & \textbf{$\Delta_{\text{gap|W}}$} \\
\midrule
\texttt{GPT-6.2-Sol} & $56.7$ & $60.0$ & $26.7$ & $56.7$ & $+30.0$ & $-3.3$ & $52.9$ & $45.1$ & $41.2$ & \textbf{$54.9$} & \textbf{$+13.7$} & \textbf{$+9.8$} \\
\texttt{Qwen4-Max} & $70.0$ & $80.0$ & $50.0$ & \textbf{$86.7$} & \textbf{$+36.7$} & \textbf{$+6.7$} & $49.0$ & $43.1$ & $27.5$ & $27.5$ & $\phantom{+}0.0$ & $-15.7$ \\
\texttt{Kimi-K3.1-Pro} & $40.0$ & $53.3$ & $16.7$ & $33.3$ & $+16.7$ & $-20.0$ & $49.0$ & \textbf{$58.8$} & $21.6$ & $25.5$ & $+3.9$ & $-33.3$ \\
\texttt{DeepSeek-V4.1-Flash} & $70.0$ & $73.3$ & $40.0$ & $53.3$ & $+13.3$ & $-20.0$ & $47.1$ & $43.1$ & $17.6$ & $19.6$ & $+2.0$ & $-23.5$ \\
\texttt{GLM-5.3} & \textbf{$73.3$} & $76.7$ & \textbf{$66.7$} & $66.7$ & $\phantom{+}0.0$ & $-10.0$ & $37.3$ & $31.4$ & $9.8$ & $3.9$ & $-5.9$ & $-27.5$ \\
\bottomrule
\end{tabular}%
}
\vspace{2pt}
\caption{\textbf{Controlled breakage-warning ablation (Pass@1, \%).} \textbf{Orig+W} and \textbf{Exp+W} append an identical one-sentence warning instructing the agent to check related functionality for broken behavior; $\Delta_{\text{warn}} = \text{Exp+W} - \text{Exp}$ measures direct recovery from the warning, while $\Delta_{\text{gap|W}} = \text{Exp+W} - \text{Orig+W}$ measures the remaining gap when both conditions receive the same warning.}
\label{tab:notice_ablation}
\end{table}

\begin{figure}[tp]
\centering
\includegraphics[width=\textwidth]{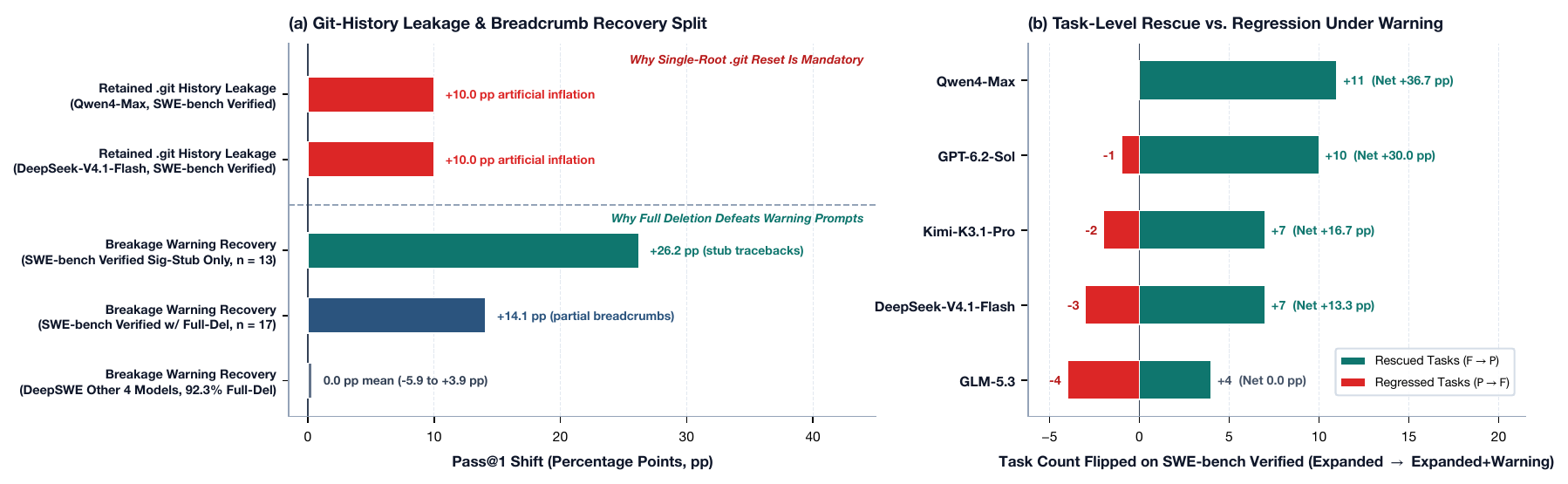}
\vspace{2pt}
\caption{\textbf{Git-history leakage control and warning recovery analysis.} \textbf{(a)} Retaining prior \texttt{.git} commits inflates Pass@1 by $+10.0$\,pp via \texttt{git log} inspection (top), while breakage-warning recovery scales with surviving call-site/stub cues---from $+26.2$\,pp on signature-stub-only tasks ($n{=}13$) and $+14.1$\,pp on partial full-deletion tasks ($n{=}17$) down to $0.0$\,pp mean across the other four models on DeepSWE (bottom). \textbf{(b)} Task-level rescues (\texttt{F$\to$P}) versus regressions (\texttt{P$\to$F}) on Verified Hard ($30$ tasks).}
\label{fig:leakage_and_flips}
\end{figure}

Table~\ref{tab:vh30_flips} and Figure~\ref{fig:leakage_and_flips} pair the $+10.0$\,pp git-history leakage control with task-level transitions between \texttt{Exp} and \texttt{Exp+W} across all $30$ Verified Hard tasks ($233.2$ mean removed LOC). On Verified Hard, signature-stub-only tasks ($n{=}13$) recover nearly twice as much ($+26.2$\,pp) as tasks containing full deletions ($n{=}17$, $+14.1$\,pp) because runtime stub tracebacks pinpoint missing functions once broader tests are run; on deep full-deletion DeepSWE ($92.3\%$ $\mu_{\text{del}}$), all four models other than \texttt{GPT-6.2-Sol} remain at $\Delta_{\text{warn}} \in [-5.9, +3.9]$\,pp.

\begin{table}[tbp]
\centering
\scriptsize
\setlength{\tabcolsep}{4.6pt}
\resizebox{\textwidth}{!}{%
\begin{tabular}{@{}lcccccc@{}}
\toprule
\textbf{Model (Verified Hard, $30$ Tasks)} & \textbf{Exp (\%)} & \textbf{Exp+W (\%)} & \textbf{Rescued (\texttt{F$\to$P})} & \textbf{Regressed (\texttt{P$\to$F})} & \textbf{Stable Pass (\texttt{P$\to$P})} & \textbf{\texttt{Orig=P, Exp=F} Rescued} \\
\midrule
\texttt{Qwen4-Max} & $50.0$ ($15$) & \textbf{$86.7$} ($26$) & \textbf{$11$} & \textbf{$0$} & $15$ & $7 / 8$ ($87.5\%$) \\
\texttt{GPT-6.2-Sol} & $26.7$ ($8$) & $56.7$ ($17$) & $10$ & $1$ & $7$ & \textbf{$8 / 9$ ($88.9\%$)} \\
\texttt{DeepSeek-V4.1-Flash} & $40.0$ ($12$) & $53.3$ ($16$) & $7$ & $3$ & $9$ & $5 / 10$ ($50.0\%$) \\
\texttt{Kimi-K3.1-Pro} & $16.7$ ($5$) & $33.3$ ($10$) & $7$ & $2$ & $3$ & $2 / 8$ ($25.0\%$) \\
\texttt{GLM-5.3} & \textbf{$66.7$} ($20$) & $66.7$ ($20$) & $4$ & $4$ & $16$ & $4 / 6$ ($66.7\%$) \\
\bottomrule
\end{tabular}%
}
\vspace{2pt}
\caption{\textbf{Task-level transition decomposition from \texttt{Exp} to \texttt{Exp+W} on Verified Hard ($30$ tasks).}}
\label{tab:vh30_flips}
\end{table}

\section{Extended Benchmark Results}
\label{app:per_bench}

\subsection{Effort and Paired Splits}

\begin{figure}[tp]
\centering
\includegraphics[width=\textwidth]{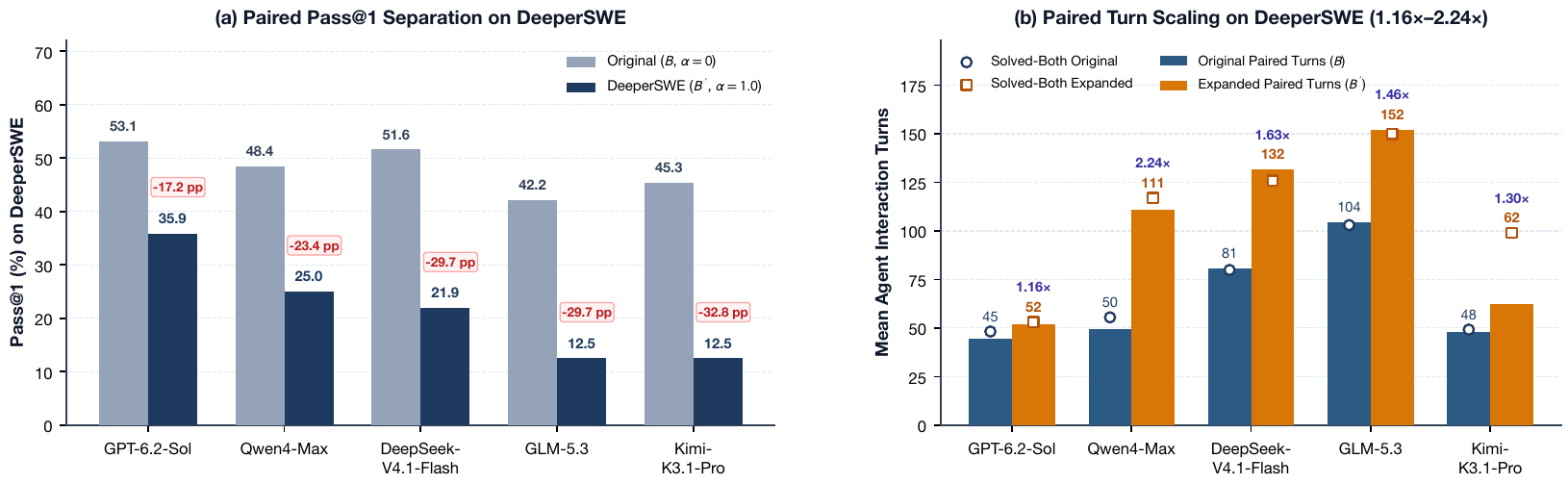}
\vspace{2pt}
\caption{\textbf{Paired Pass@1 separation on \bench{} and interaction effort scaling ($64$ tasks).} \textbf{(a)} \sys{} expansion lowers Pass@1 by $17.2$--$32.8$\,pp across all five models on \bench{} and separates scores across a $23.4$\,pp range ($12.5\%$--$35.9\%$). \textbf{(b)} Across strictly paired completed runs on \bench{}, mean agent interaction turns increase by $1.16\times$--$2.24\times$ overall and by $1.10\times$--$2.11\times$ on tasks solved in both conditions.}
\label{fig:paired_results_turns}
\end{figure}

\paragraph{Model Checkpoints and Evaluation Harness.}
All evaluations execute inside \texttt{mini-swe-agent} \citep{yang2024sweagent} under matched container limits ($4$ vCPUs, $16$\,GiB RAM, $32$\,GiB disk, $250$-step cap; $3{,}000$\,s episode timeout on DeepSWE, SWE-bench Pro, and \texttt{GPT-6.2-Sol} batches, and $3{,}600$\,s on the remaining four-model SWE-bench Verified Hard and Multilingual batches). Specifically, \texttt{DeepSeek-\allowbreak V4.1-\allowbreak Flash} uses checkpoint \texttt{deepseek-\allowbreak v4.1-\allowbreak flash-\allowbreak 1017}, \texttt{GPT-\allowbreak 6.2-\allowbreak Sol} uses LiteLLM's Responses API (\texttt{reasoning.\allowbreak effort=max}), \texttt{Qwen4-Max}, \texttt{GLM-5.3}, and \texttt{Kimi-K3.1-Pro} use their hosted API aliases (\texttt{qwen4-max}, \texttt{glm-5.3}, \texttt{kimi-k3.1-pro}), and \texttt{Ling-\allowbreak 3.0-\allowbreak Flash} maps to \texttt{ling-\allowbreak 3.0-\allowbreak flash}. Across all $64$ pairs of \bench{}, Figure~\ref{fig:paired_results_turns} and \mbox{Table~\ref{tab:effort_turns}} summarize paired Pass@1 separation, strictly paired interaction-turn scaling ($1.16\times$--$2.24\times$ on tasks completed in both conditions; $1.10\times$--$2.11\times$ on pairs solved in both conditions), wall-clock duration, and execution timeouts ($20 \to 79$).

\begin{table}[tbp]
\centering
\scriptsize
\setlength{\tabcolsep}{4.2pt}
\resizebox{\textwidth}{!}{%
\begin{tabular}{@{}lcccccc@{}}
\toprule
\textbf{Model (\bench{}, $64$ Tasks)} & \textbf{Paired Turns ($n$)} & \textbf{Ratio} & \textbf{Solved-Both Turns ($n$)} & \textbf{Mean Dur.\ (min)} & \textbf{DeepSWE-$45$ Turns} & \textbf{Timeouts ($B \to B'$)} \\
\midrule
\texttt{GPT-6.2-Sol} & $44.6 \to 51.9$ ($50$) & $1.16\times$ & $48.2 \to 53.0$ ($20$) & $22.6 \to 24.5$ & $51.1 \to 60.0$ & $0 \to 2$ \\
\texttt{Qwen4-Max} & $49.6 \to 111.1$ ($39$) & $2.24\times$ & $55.5 \to 116.9$ ($11$) & $17.9 \to 29.5$ & $70.3 \to 131.4$ & $0 \to 20$ \\
\texttt{DeepSeek-V4.1-Flash} & $80.8 \to 131.7$ ($57$) & $1.63\times$ & $79.9 \to 125.8$ ($8$) & $16.3 \to 26.0$ & $95.3 \to 159.0$ & $1 \to 1$ \\
\texttt{GLM-5.3} & $104.3 \to 152.2$ ($19$) & $1.46\times$ & $103.0 \to 150.0$ ($3$) & $31.8 \to 39.0$ & $133.0 \to 186.7$ & $14 \to 38$ \\
\texttt{Kimi-K3.1-Pro} & $47.8 \to 62.3$ ($40$) & $1.30\times$ & $49.2 \to 99.0$ ($4$) & $26.0 \to 27.2$ & $60.8 \to 78.9$ & $5 \to 18$ \\
\bottomrule
\end{tabular}%
}
\vspace{2pt}
\caption{\textbf{Agent interaction effort scaling across the $64$ task pairs of \bench{}.} \emph{Paired Turns ($n$)} averages over tasks completed with step logs in both conditions; \emph{Solved-Both Turns ($n$)} restricts to tasks passed in both conditions ($20, 11, 8, 3, 4$ pairs, matching Table~\ref{tab:main_results}). Agent execution timeouts rise $4.0\times$ ($20 \to 79$; total non-completions $37 \to 103$).}
\label{tab:effort_turns}
\end{table}

\subsection{Per-Language Results}

\begin{figure}[tp]
\centering
\includegraphics[width=\textwidth]{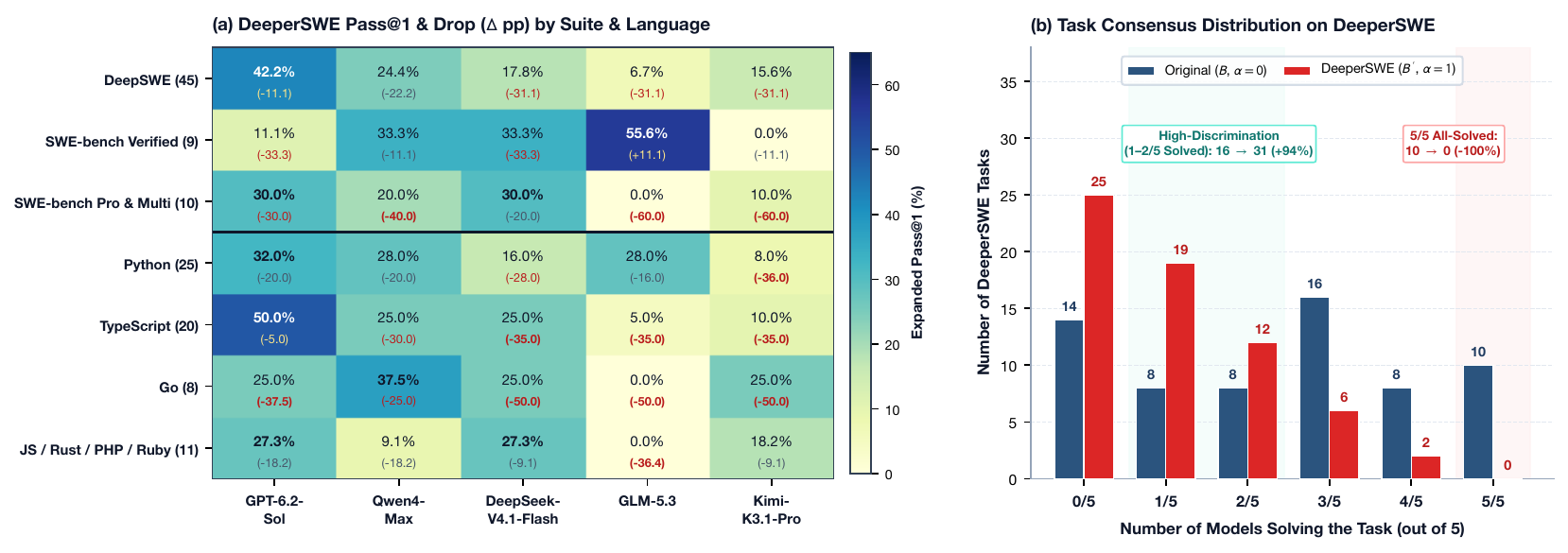}
\vspace{2pt}
\caption{\textbf{Language specialization and task-consensus distribution on \bench{} ($64$ tasks).} \textbf{(a)} Heatmap reporting Expanded Pass@1 and paired drop ($\Delta$\,pp) across source benchmarks and language cohorts. \textbf{(b)} Number of tasks solved by $k \in \{0,\dots,5\}$ models: task expansion eliminates $100\%$ of $5/5$-solved tasks ($10 \to 0$) while lifting discriminative $1$--$2/5$-solved tasks from $16 \to 31$ ($+94\%$).}
\label{fig:specialization_consensus}
\end{figure}

Figure~\ref{fig:specialization_consensus} and Table~\ref{tab:per_language_pass1} disaggregate \bench{} ($64$ task pairs) across source benchmarks, language cohorts, and task-level consensus counts. Distinct specializations emerge on expanded multi-file tasks: \texttt{GPT-6.2-Sol} leads on Python ($52.0\% \to 32.0\%$) and TypeScript ($55.0\% \to 50.0\%$) and ties for first on the remaining polyglot cohort (JavaScript, Rust, PHP, and Ruby; $45.5\% \to 27.3\%$); \texttt{Qwen4-Max} leads on Go ($62.5\% \to 37.5\%$).

\begin{table}[tbp]
\centering
\scriptsize
\setlength{\tabcolsep}{3.6pt}
\resizebox{\textwidth}{!}{%
\begin{tabular}{@{}lcccccccc@{}}
\toprule
\textbf{Language Cohort} & \textbf{Pairs / Repos} & \textbf{Removed Fn ($\mu_{\text{del}}$ / $\mu_{\text{sig}}$)} & \textbf{Mean / Med.\ LOC} & \textbf{\texttt{GPT-6.2-Sol}} & \textbf{\texttt{Qwen4-Max}} & \textbf{\texttt{DeepSeek-V4.1-F}} & \textbf{\texttt{GLM-5.3}} & \textbf{\texttt{Kimi-K3.1-Pro}} \\
\midrule
Python & $25$ / $19$ & $2{,}268$ ($1{,}945$ / $323$) & $1{,}449.4$ / $757$ & \textbf{$52.0 \to 32.0$} & $48.0 \to 28.0$ & $44.0 \to 16.0$ & $44.0 \to 28.0$ & $44.0 \to 8.0$ \\
TypeScript & $20$ / $14$ & $1{,}939$ ($1{,}751$ / $188$) & $1{,}719.5$ / $1{,}108.5$ & \textbf{$55.0 \to 50.0$} & $55.0 \to 25.0$ & $60.0 \to 25.0$ & $40.0 \to 5.0$ & $45.0 \to 10.0$ \\
Go & $8$ / $8$ & $2{,}961$ ($2{,}751$ / $210$) & $7{,}868.0$ / $4{,}410.5$ & $62.5 \to 25.0$ & \textbf{$62.5 \to 37.5$} & $75.0 \to 25.0$ & $50.0 \to 0.0$ & $75.0 \to 25.0$ \\
JS / Rust / PHP / Ruby & $11$ / $10$ & $2{,}817$ ($2{,}705$ / $112$) & $3{,}343.9$ / $1{,}711$ & \textbf{$45.5 \to 27.3$} & $27.3 \to 9.1$ & \textbf{$36.4 \to 27.3$} & $36.4 \to 0.0$ & $27.3 \to 18.2$ \\
\midrule
\textbf{All \bench{}} & \textbf{$64$ / $51$} & \textbf{$9{,}985$ ($9{,}152$ / $833$)} & \textbf{$2{,}661.8$ / $1{,}256.5$} & \textbf{$53.1 \to 35.9$} & $48.4 \to 25.0$ & $51.6 \to 21.9$ & $42.2 \to 12.5$ & $45.3 \to 12.5$ \\
\bottomrule
\end{tabular}%
}
\vspace{2pt}
\caption{\textbf{Per-language structural statistics and \texttt{Original $\to$ Expanded} Pass@1 (\%) across \bench{} ($64$ pairs, $51$ repositories; per-language task counts in Table~\ref{tab:benchmark_stats}).} Bold entries denote the highest Expanded Pass@1 in each row.}
\label{tab:per_language_pass1}
\end{table}

\section{Failure Modes and RL Calibration}
\label{app:diagnostics}

\subsection{Depth Failure Modes}

\begin{figure}[!tp]
\centering
\includegraphics[width=\textwidth]{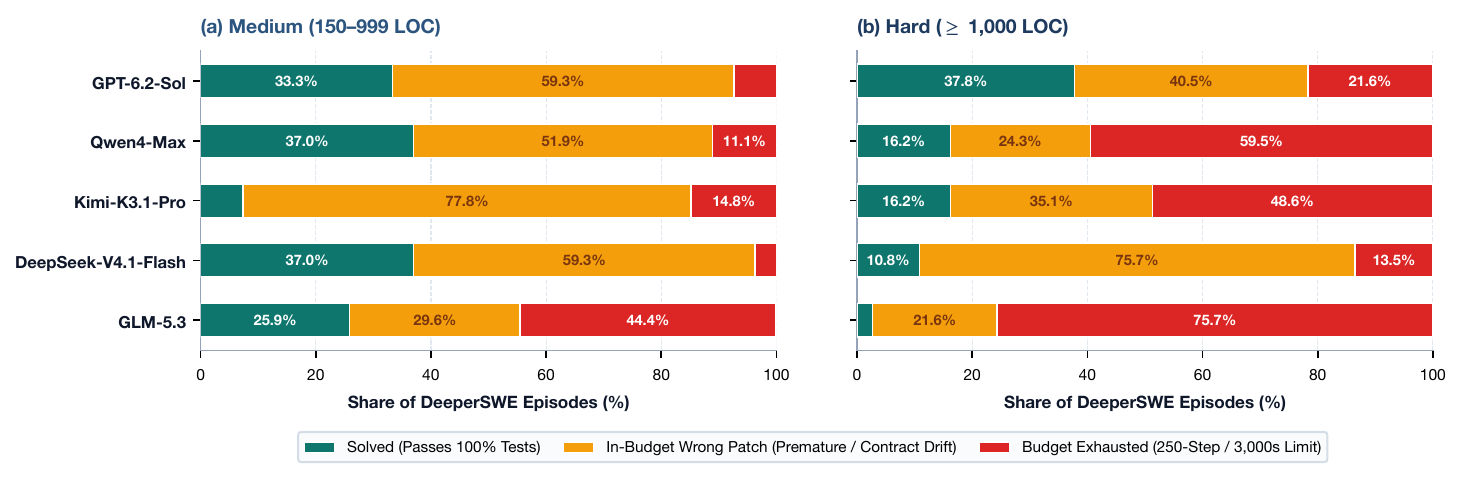}
\vspace{2pt}
\caption{\textbf{Episode outcome breakdown across Medium ($150$--$999$ LOC) and Hard ($\ge 1{,}000$ LOC) tiers of \bench{} ($320$ expanded episodes across $64$ pairs $\times 5$ models).} On Hard tasks ($n{=}37$, right), search-budget exhaustion dominates \texttt{GLM-5.3} ($75.7\%$) and \texttt{Qwen4-Max} ($59.5\%$), whereas in-budget wrong-patch submission dominates \texttt{DeepSeek-V4.1-Flash} ($75.7\%$).}
\label{fig:dual_failure_mechanisms}
\end{figure}

Figure~\ref{fig:dual_failure_mechanisms} and Table~\ref{tab:cliff_mechanisms} decompose all $64 \times 5 = 320$ expanded episodes on \textbf{\bench{}} across its \textbf{Medium} ($150$--$999$ removed LOC, $n{=}27$) and \textbf{Hard} ($\ge 1{,}000$ removed LOC, $n{=}37$; Section~\ref{sec:rq3_analysis}) tiers into three mutually exclusive outcomes: (1) \textbf{Solved} (passes $100\%$ of $T_{\text{eval}}$), (2) \textbf{In-Budget Wrong Patch} (terminates normally within $250$ steps / $3{,}000$--$3{,}600$\,s and fails $T_{\text{eval}}$), and (3) \textbf{Budget Exhausted / Non-Completion} (hits the $250$-step cap, episode timeout, or harness abort). Five-model mean Pass@1 drops grow from $-20.0$\,pp on Medium ($48.1\% \to 28.1\%$) to $-31.4$\,pp on Hard ($48.1\% \to 16.8\%$). Across \textbf{\bench{}} ($n{=}64$), the four models other than \texttt{GPT-6.2-Sol} split between budget exhaustion / non-completion (\texttt{GLM-5.3} $62.5\%$, \texttt{Qwen4-Max} $39.1\%$, rising to $75.7\%$ and $59.5\%$ on Hard) and in-budget unresolved patches (\texttt{DeepSeek-V4.1-Flash} $68.8\%$, rising to $75.7\%$ on Hard), whereas \texttt{GPT-6.2-Sol} maintains $15.6\%$ non-completion and $35.9\%$ solved ($37.8\%$ on Hard).

\begin{table}[!htbp]
\centering
\scriptsize
\setlength{\tabcolsep}{4.0pt}
\resizebox{\textwidth}{!}{%
\begin{tabular}{@{}llcccc@{}}
\toprule
\textbf{\bench{} Tier} & \textbf{Model} & \textbf{Orig.\ Pass@1 (\%)} & \textbf{Exp.\ Solved (\%)} & \textbf{In-Budget Wrong Patch (\%)} & \textbf{Budget Exhausted / Non-Comp.\ (\%)} \\
\midrule
\multirow{5}{*}{\textbf{Medium ($150$--$999$ LOC)} ($n{=}27$)}
  & \texttt{Qwen4-Max} & $48.1$ ($13$) & \textbf{$37.0$} ($10$) & $51.9$ ($14$) & $11.1$ ($3$) \\
  & \texttt{DeepSeek-V4.1-Flash} & \textbf{$51.9$} ($14$) & \textbf{$37.0$} ($10$) & $59.3$ ($16$) & \textbf{$3.7$} ($1$) \\
  & \texttt{GPT-6.2-Sol} & \textbf{$51.9$} ($14$) & $33.3$ ($9$) & $59.3$ ($16$) & $7.4$ ($2$) \\
  & \texttt{GLM-5.3} & $44.4$ ($12$) & $25.9$ ($7$) & $29.6$ ($8$) & $44.4$ ($12$) \\
  & \texttt{Kimi-K3.1-Pro} & $44.4$ ($12$) & $7.4$ ($2$) & $77.8$ ($21$) & $14.8$ ($4$) \\
\midrule
\multirow{5}{*}{\textbf{Hard ($\ge 1{,}000$ LOC)} ($n{=}37$)}
  & \texttt{GPT-6.2-Sol} & \textbf{$54.1$} ($20$) & \textbf{$37.8$} ($14$) & $40.5$ ($15$) & $21.6$ ($8$) \\
  & \texttt{Qwen4-Max} & $48.6$ ($18$) & $16.2$ ($6$) & $24.3$ ($9$) & $59.5$ ($22$) \\
  & \texttt{Kimi-K3.1-Pro} & $45.9$ ($17$) & $16.2$ ($6$) & $35.1$ ($13$) & $48.6$ ($18$) \\
  & \texttt{DeepSeek-V4.1-Flash} & $51.4$ ($19$) & $10.8$ ($4$) & $75.7$ ($28$) & \textbf{$13.5$} ($5$) \\
  & \texttt{GLM-5.3} & $40.5$ ($15$) & $2.7$ ($1$) & $21.6$ ($8$) & $75.7$ ($28$) \\
\midrule
\multirow{5}{*}{\textbf{All \bench{}} ($n{=}64$)}
  & \texttt{GPT-6.2-Sol} & \textbf{$53.1$} ($34$) & \textbf{$35.9$} ($23$) & $48.4$ ($31$) & $15.6$ ($10$) \\
  & \texttt{Qwen4-Max} & $48.4$ ($31$) & $25.0$ ($16$) & $35.9$ ($23$) & $39.1$ ($25$) \\
  & \texttt{DeepSeek-V4.1-Flash} & $51.6$ ($33$) & $21.9$ ($14$) & $68.8$ ($44$) & \textbf{$9.4$} ($6$) \\
  & \texttt{GLM-5.3} & $42.2$ ($27$) & $12.5$ ($8$) & $25.0$ ($16$) & $62.5$ ($40$) \\
  & \texttt{Kimi-K3.1-Pro} & $45.3$ ($29$) & $12.5$ ($8$) & $53.1$ ($34$) & $34.4$ ($22$) \\
\bottomrule
\end{tabular}%
}
\vspace{2pt}
\caption{\textbf{Outcome breakdown across Medium ($150$--$999$ LOC, $n{=}27$) and Hard ($\ge 1{,}000$ LOC, $n{=}37$) tiers of \bench{} ($n{=}64$) across five frontier models.} Counts in parentheses sum to the tier size $n$ across the three right-most columns.}
\label{tab:cliff_mechanisms}
\end{table}

\subsection{Five-Level RL Calibration}

\begin{figure}[!tp]
\centering
\includegraphics[width=\textwidth]{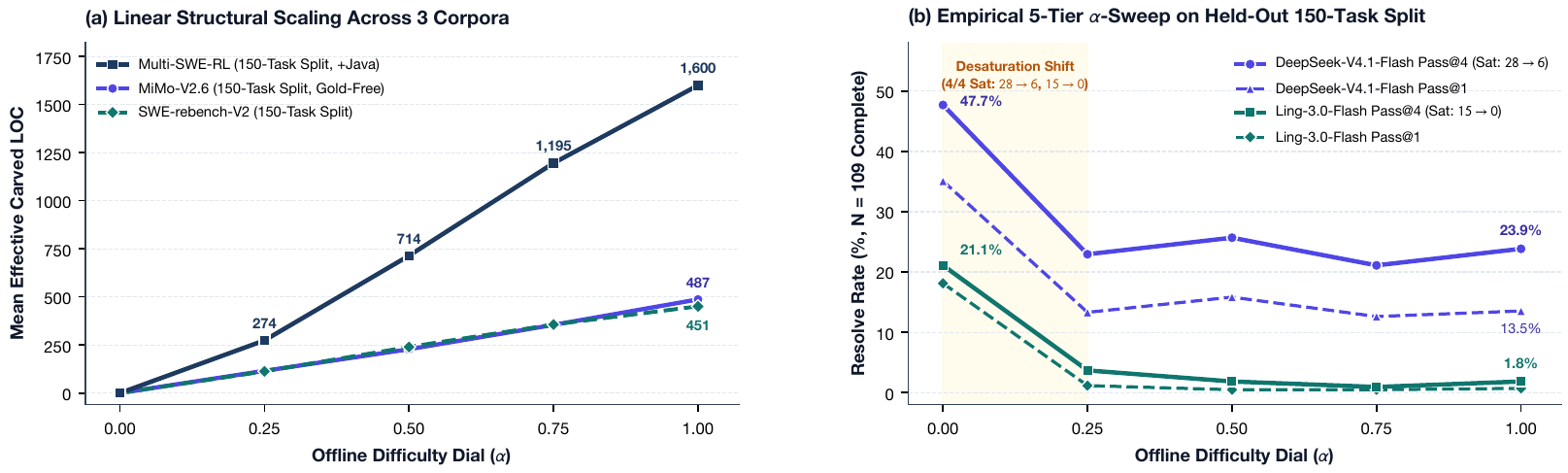}
\vspace{2pt}
\caption{\textbf{Linear removed-code scaling across held-out splits and five-level calibration on SWE-rebench-V2.} \textbf{(a)} Mean removed LOC scales linearly with $\alpha \in \{0, 0.25, 0.50, 0.75, 1.0\}$ across the $150$-task held-out splits of Multi-SWE-RL ($0 \to 1{,}600$ LOC), MiMo-V2.6-RL-oss ($0 \to 487$ LOC), and SWE-rebench-V2 ($0 \to 451$ LOC). \textbf{(b)} Pass@1 and Pass@4 across the $N{=}109$ matched held-out seeds of SWE-rebench-V2 with complete four-rollout evaluations for both \texttt{Ling-3.0-Flash} and \texttt{DeepSeek-V4.1-Flash}.}
\label{fig:curriculum_scaling}
\end{figure}

\begin{figure}[!tp]
\centering
\includegraphics[width=\textwidth]{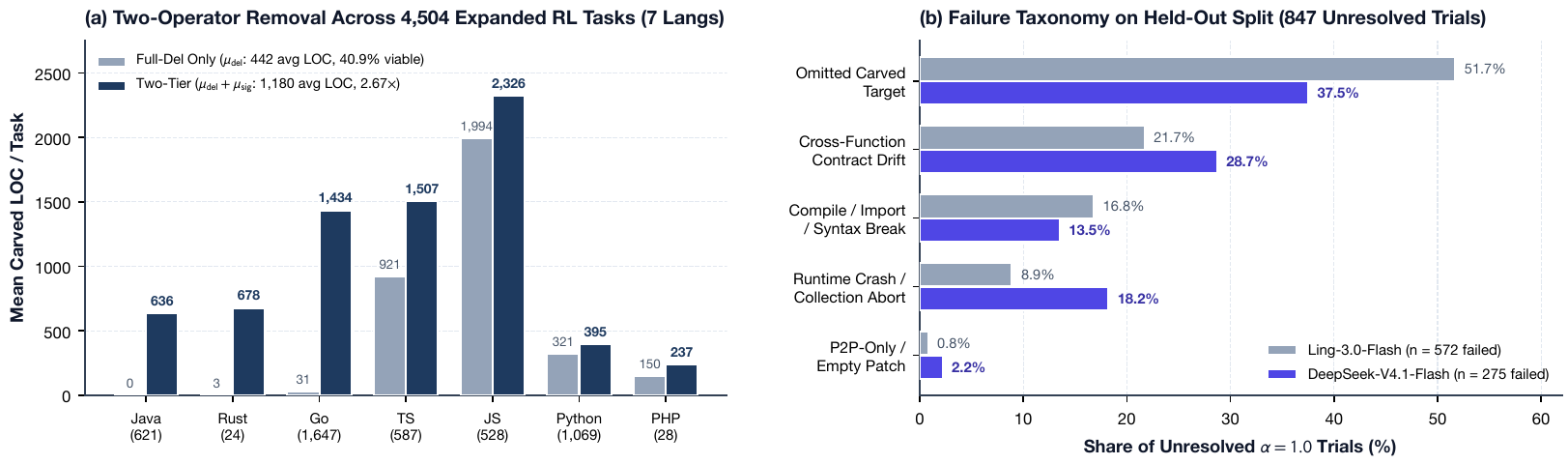}
\vspace{2pt}
\caption{\textbf{Two-operator removal scaling and failure-mode shift.} \textbf{(a)} Across all $4{,}504$ verified RL seeds spanning seven languages, combining $\mu_{\text{del}} + \mu_{\text{sig}}$ increases mean removed code by $2.67\times$ over $\mu_{\text{del}}$ alone ($442.2 \to 1{,}180.2$ LOC; $2.99\times$ on SWE-rebench-V2). \textbf{(b)} Root-cause taxonomy across $847$ sampled unresolved $\alpha{=}1.0$ rollouts on the SWE-rebench-V2 held-out split.}
\label{fig:search_and_failure}
\end{figure}

\begin{figure}[!tp]
\centering
\includegraphics[width=\textwidth]{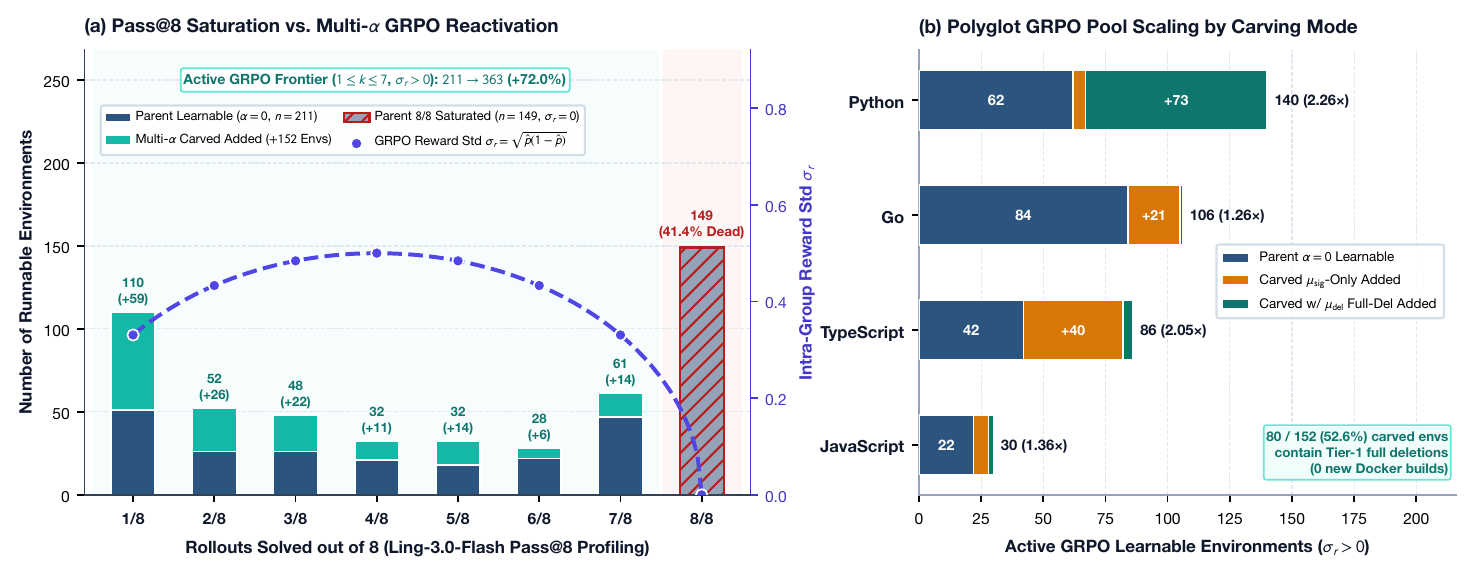}
\vspace{2pt}
\caption{\textbf{Pass@8 desaturation and per-language GRPO trainable pool expansion on the SWE-rebench-V2 training split (\texttt{Ling-3.0-Flash}).} \textbf{(a)} Among solvable $\alpha{=}0$ tasks, $149$ ($41.4\%$) pass all $8/8$ rollouts ($\sigma_r = 0$); five-level expansion adds $+152$ trainable instances across $1 \le k \le 7$ ($211 \to 363$, $+72.0\%$). \textbf{(b)} Trainable pool expansion across the four major languages ($362$ instances; $1$ PHP instance omitted for clarity; $80/152 = 52.6\%$ of added instances contain $\mu_{\text{del}}$).}
\label{fig:rl_desaturation}
\end{figure}

Figures~\ref{fig:curriculum_scaling}--\ref{fig:rl_desaturation} and Tables~\ref{tab:rl_desaturation}--\ref{tab:five_tier_cross_source} provide per-level $\alpha$ calibration curves, two-operator yield comparisons, failure taxonomies, and per-language breakdowns across SWE-rebench-V2, MiMo-V2.6-RL-oss, and Multi-SWE-RL (supporting Sections~\ref{sec:alpha_calibration}--\ref{sec:rq4_rl}; out of $450$ held-out seeds across the three corpora, $363 = 144 + 107 + 112$ completed all $4 \times 5 = 20$ rollouts, with the remainder omitted due to container startup or registry timeouts). To verify that the $\text{Pass@}4$ trainable-pool gains in Section~\ref{sec:rq4_rl} also hold at a larger GRPO group size ($k{=}8$), Table~\ref{tab:rl_desaturation} and Figure~\ref{fig:rl_desaturation} additionally profile \texttt{Ling-3.0-Flash} on a separate training-side study across $1{,}243$ clean training tasks of SWE-rebench-V2 ($125$ multi-level-expanded seeds profiled out of $149$ original $8/8$ all-pass seeds), where five-level expansion reactivates $37.6\%$ ($47/125$) of profiled all-pass seeds and grows the positive-variance pool ($\sigma_r > 0$) by $+72.0\%$ ($211 \to 363$ instances across $258$ unique seeds; $360$ instances have $8$ rollouts and $3$ have $6$--$7$).

\begin{table}[!htbp]
\centering
\scriptsize
\setlength{\tabcolsep}{4.2pt}
\resizebox{\textwidth}{!}{%
\begin{tabular}{@{}lcccc@{}}
\toprule
\textbf{\texttt{Ling-3.0-Flash} Training Slice / Pool (\texttt{Pass@8} on SWE-rebench-V2)} & \textbf{All-Pass ($8/8$)} & \textbf{Zero-Pass ($0/8$)} & \textbf{Trainable ($1$--$7/8$)} & \textbf{Reward Std $\bar{\sigma}_r$ / Gain} \\
\midrule
\multicolumn{5}{@{}l}{\emph{A. Original Seed Tasks ($\alpha = 0$, $1{,}243$ clean training tasks across $6$ languages)}} \\
All Original Tasks ($\alpha = 0$, $n{=}1{,}243$) & $12.0\%$ ($149$) & $71.0\%$ ($883$) & $17.0\%$ ($211$) & $\sigma_r = 0$ on $8/8$ \\
\quad Solvable Subset ($\text{Pass@}8 > 0$, $n{=}360$) & $41.4\%$ ($149$) & $0.0\%$ ($0$) & $58.6\%$ ($211$) & $41.4\%$ zero-variance \\
\midrule
\multicolumn{5}{@{}l}{\emph{B. Desaturation of $8/8$ All-Pass Seeds ($125$ unique all-pass seeds profiled; $47/125 = 37.6\%$ reactivated)}} \\
Expanded Level $\alpha = 0.25$ ($n{=}84$) & $2.4\%$ ($2$) & $72.6\%$ ($61$) & $25.0\%$ ($21$) & $\bar{\sigma}_r = 0.1000$ \\
Expanded Level $\alpha = 0.50$ ($n{=}101$) & $1.0\%$ ($1$) & $70.3\%$ ($71$) & $28.7\%$ ($29$) & $\bar{\sigma}_r = 0.1163$ \\
Expanded Level $\alpha = 0.75$ ($n{=}44$) & $4.5\%$ ($2$) & $65.9\%$ ($29$) & \textbf{$29.5\%$ ($13$)} & $\bar{\sigma}_r =$ \textbf{$0.1178$} \\
Expanded Level $\alpha = 1.00$ ($n{=}80$) & $1.3\%$ ($1$) & $71.3\%$ ($57$) & $27.5\%$ ($22$) & $\bar{\sigma}_r = 0.1050$ \\
\midrule
\multicolumn{5}{@{}l}{\emph{C. Resulting Trainable GRPO Pools ($\sigma_r > 0$, Zero New Docker Builds)}} \\
Original Tasks Only ($\alpha = 0$) & $0.0\%$ ($0$) & $0.0\%$ ($0$) & $211$ instances ($211$ seeds) & $1.00\times$ \\
Shallow/Mid Pool ($\alpha \in \{0, 0.25, 0.50\}$) & $0.0\%$ ($0$) & $0.0\%$ ($0$) & \textbf{$298$ instances} ($249$ seeds) & \textbf{$+41.2\%$} trainable \\
\textbf{Full Five-Level Pool ($\alpha \in [0, 1]$)} & \textbf{$0.0\%$ ($0$)} & \textbf{$0.0\%$ ($0$)} & \textbf{$363$ instances ($258$ seeds)} & \textbf{$+72.0\%$ trainable} \\
\bottomrule
\end{tabular}%
}
\vspace{2pt}
\caption{\textbf{Large-scale $\text{Pass@}8$ desaturation and trainable GRPO pool expansion on the SWE-rebench-V2 training split (\texttt{Ling-3.0-Flash}).} Among $360$ solvable original tasks, $41.4\%$ ($149$) pass all $8/8$ rollouts ($\sigma_r{=}0$). Multi-level expansion reactivates $37.6\%$ ($47/125$) of profiled all-pass seeds and grows trainable instances ($\sigma_r > 0$) by $+72.0\%$ ($211 \to 363$).}
\label{tab:rl_desaturation}
\end{table}

\begin{table}[!htbp]
\centering
\scriptsize
\setlength{\tabcolsep}{3.4pt}
\resizebox{\textwidth}{!}{%
\begin{tabular}{@{}ccccccccccc@{}}
\toprule
& & \multicolumn{4}{c}{\textbf{\texttt{Ling-3.0-Flash} ($k{=}4$ Rollouts / Task)}} & \multicolumn{5}{c}{\textbf{\texttt{DeepSeek-V4.1-Flash} ($k{=}4$ Rollouts / Task)}} \\
\cmidrule(lr){3-6}\cmidrule(l){7-11}
\textbf{Level $\alpha$} & \textbf{Mean LOC} & \textbf{Pass@1 ($N{=}109$)} & \textbf{Pass@4 ($N{=}109$)} & \textbf{Pass@4 ($N{=}112$)} & \textbf{All-Pass $4/4$ ($109$ / $112$)} & \textbf{Pass@1 ($N{=}109$)} & \textbf{Pass@4 ($N{=}109$)} & \textbf{Pass@4 ($N{=}114$)} & \textbf{All-Pass $4/4$ ($109$ / $114$)} & \textbf{Go / Py / TS Pass@4} \\
\midrule
$\alpha = 0.00$ & $0.0$ & $18.12\%$ & $21.10\%$ & $20.54\%$ & $15$ / $15$ & $35.09\%$ & $47.71\%$ & $46.49\%$ & $28$ / $28$ & $33.3 / 61.3 / 50.0\%$ \\
$\alpha = 0.25$ & $112.7$ & $1.15\%$ & $3.67\%$ & $3.57\%$ & $0$ / $0$ & $13.30\%$ & $22.94\%$ & $22.81\%$ & $6$ / $6$ & $11.1 / 38.7 / 27.8\%$ \\
$\alpha = 0.50$ & $239.8$ & $0.46\%$ & $1.83\%$ & $1.79\%$ & $0$ / $0$ & $15.83\%$ & $25.69\%$ & $26.32\%$ & $8$ / $8$ & $11.1 / 38.7 / 33.3\%$ \\
$\alpha = 0.75$ & $356.5$ & $0.46\%$ & $0.92\%$ & $0.89\%$ & $0$ / $0$ & $12.61\%$ & $21.10\%$ & $21.93\%$ & $6$ / $6$ & $4.4 / 32.3 / 33.3\%$ \\
$\alpha = 1.00$ & $450.7$ & $0.69\%$ & $1.83\%$ & $1.79\%$ & $0$ / $0$ & $13.53\%$ & $23.85\%$ & $24.56\%$ & $6$ / $6$ & $4.4 / 29.0 / 38.9\%$ \\
\bottomrule
\end{tabular}%
}
\vspace{2pt}
\caption{\textbf{Five-level $\alpha$ calibration metrics on complete four-rollout seeds of the SWE-rebench-V2 held-out split ($N{=}112$ for \texttt{Ling-3.0-Flash}, $N{=}114$ for \texttt{DeepSeek-V4.1-Flash}, and $N{=}109$ matched complete seeds).} \emph{All-Pass $4/4$} counts tasks solved on all four rollouts ($\sigma_r = 0$).}
\label{tab:five_tier_full}
\end{table}

\begin{table}[!htbp]
\centering
\scriptsize
\setlength{\tabcolsep}{4.0pt}
\resizebox{\textwidth}{!}{%
\begin{tabular}{@{}llccccc@{}}
\toprule
\textbf{Source Dataset} & \textbf{Language} & \textbf{Verified / Eligible (\%)} & \textbf{Mean LOC} & \textbf{Seeds w/ $\mu_{\text{del}}$ (\%)} & \textbf{Two-Operator Ratio} \\
\midrule
\multirow{6}{*}{MiMo-V2.6-RL-oss (Gold-Free)}
  & Python & $598 / 684$ ($87.4\%$) & $358.7$ & $560 / 598$ ($93.6\%$) & $1.07\times$ \\
  & Go & $364 / 453$ ($80.4\%$) & $763.0$ & $55 / 364$ ($15.1\%$) & \textbf{$6.62\times$} \\
  & JavaScript & $193 / 247$ ($78.1\%$) & $616.0$ & $188 / 193$ ($97.4\%$) & $1.03\times$ \\
  & TypeScript & $88 / 119$ ($73.9\%$) & $846.9$ & $78 / 88$ ($88.6\%$) & $1.13\times$ \\
  & PHP & $14 / 16$ ($87.5\%$) & $238.6$ & $10 / 14$ ($71.4\%$) & $1.40\times$ \\
  & Rust & $2 / 3$ ($66.7\%$) & $1{,}211.5$ & $1 / 2$ ($50.0\%$) & $2.00\times$ \\
\cmidrule(lr){2-6}
  & \textbf{MiMo Total} & \textbf{$1{,}259 / 1{,}522$ ($82.7\%$)} & \textbf{$549.2$} & \textbf{$892 / 1{,}259$ ($70.8\%$)} & \textbf{$1.41\times$} \\
\midrule
\multirow{4}{*}{Multi-SWE-RL (Human Gold)}
  & Go & $727 / 804$ ($90.4\%$) & $2{,}564.1$ & $5 / 727$ ($0.7\%$) & \textbf{$145.4\times$} \\
  & \textbf{Java} & \textbf{$621 / 628$ ($98.9\%$)} & $635.9$ & \textbf{$0 / 621$ ($0.0\%$)} & \textbf{$0\% \to 100\%$} \\
  & JavaScript & $230 / 293$ ($78.5\%$) & $4{,}747.6$ & $230 / 230$ ($100.0\%$) & $1.00\times$ \\
  & TypeScript & $210 / 256$ ($82.0\%$) & $3{,}434.7$ & $193 / 210$ ($91.9\%$) & $1.09\times$ \\
\cmidrule(lr){2-6}
  & \textbf{Multi-SWE-RL Total} & \textbf{$1{,}788 / 1{,}981$ ($90.3\%$)} & \textbf{$2{,}277.5$} & \textbf{$428 / 1{,}788$ ($23.9\%$)} & \textbf{$4.18\times$} \\
\bottomrule
\end{tabular}%
}
\vspace{2pt}
\caption{\textbf{Per-language construction yield and two-operator ablation across \texttt{MiMo-V2.6-RL-oss} ($1{,}259$ verified seeds, gold-free) and \texttt{Multi-SWE-RL} ($1{,}788$ verified seeds, $30$ repos).} In statically compiled Go and Java, signature stubs ($\mu_{\text{sig}}$) are essential for high-yield expansion ($0\% \to 100\%$ on Java, $145.4\times$ on Multi-SWE-RL Go, $6.62\times$ on MiMo Go).}
\label{tab:cross_source_lang_breakdown}
\end{table}

\begin{table}[!htbp]
\centering
\scriptsize
\setlength{\tabcolsep}{3.4pt}
\resizebox{\textwidth}{!}{%
\begin{tabular}{@{}ccccccccccc@{}}
\toprule
& \multicolumn{5}{c}{\textbf{\texttt{MiMo-V2.6-RL-oss} (Gold-Free, $N{=}144$, \texttt{Ling-3.0-Flash})}} & \multicolumn{5}{c}{\textbf{\texttt{Multi-SWE-RL} ($N{=}107$, \texttt{Ling-3.0-Flash})}} \\
\cmidrule(lr){2-6}\cmidrule(l){7-11}
\textbf{Level $\alpha$} & \textbf{Mean LOC} & \textbf{Pass@1} & \textbf{Pass@4} & \textbf{All-Pass $4/4$} & \textbf{Py / Go / TS / JS} & \textbf{Mean LOC} & \textbf{Pass@1} & \textbf{Pass@4} & \textbf{All-Pass $4/4$} & \textbf{Go / Java / JS / TS} \\
\midrule
$\alpha = 0.00$ & $0.0$ & $42.71\%$ & $68.75\%$ & $26$ & $78.0 / 67.4 / 70.8 / 40.0\%$ & $0.0$ & $36.45\%$ & $50.47\%$ & $27$ & $54.0 / 12.5 / 35.0 / 65.5\%$ \\
$\alpha = 0.25$ & $115.6$ & $13.37\%$ & $24.31\%$ & $7$ & $22.0 / 17.4 / 25.0 / 35.0\%$ & $273.7$ & $0.93\%$ & $1.87\%$ & $0$ & $0.0 / 0.0 / 5.0 / 3.4\%$ \\
$\alpha = 0.50$ & $227.7$ & $11.46\%$ & $24.31\%$ & $6$ & $24.0 / 17.4 / 20.8 / 40.0\%$ & $714.2$ & $0.47\%$ & $1.87\%$ & $0$ & $0.0 / 0.0 / 5.0 / 3.4\%$ \\
$\alpha = 0.75$ & $354.3$ & $8.85\%$ & $21.53\%$ & $1$ & $22.0 / 10.9 / 29.2 / 30.0\%$ & $1{,}195.3$ & $0.70\%$ & $1.87\%$ & $0$ & $0.0 / 0.0 / 5.0 / 3.4\%$ \\
$\alpha = 1.00$ & $486.8$ & $7.81\%$ & $18.06\%$ & $0$ & $16.0 / 10.9 / 20.8 / 30.0\%$ & $1{,}599.6$ & $0.70\%$ & $2.80\%$ & $0$ & $0.0 / 0.0 / 10.0 / 3.4\%$ \\
\bottomrule
\end{tabular}%
}
\vspace{2pt}
\caption{\textbf{Five-level $\alpha$ calibration metrics on complete four-rollout held-out seeds of \texttt{MiMo-V2.6-RL-oss} ($N{=}144$, $6$ languages) and \texttt{Multi-SWE-RL} ($N{=}107$, $4$ languages including Java) using \texttt{Ling-3.0-Flash} ($k{=}4$ rollouts/task).} Both datasets eliminate $100\%$ of $4/4$ all-pass tasks ($26 \to 0$ and $27 \to 0$) at $\alpha{=}1.0$.}
\label{tab:five_tier_cross_source}
\end{table}

\section{Qualitative Case Studies}
\label{app:case_studies}

\begin{figure}[!tp]
\centering
\includegraphics[width=\textwidth]{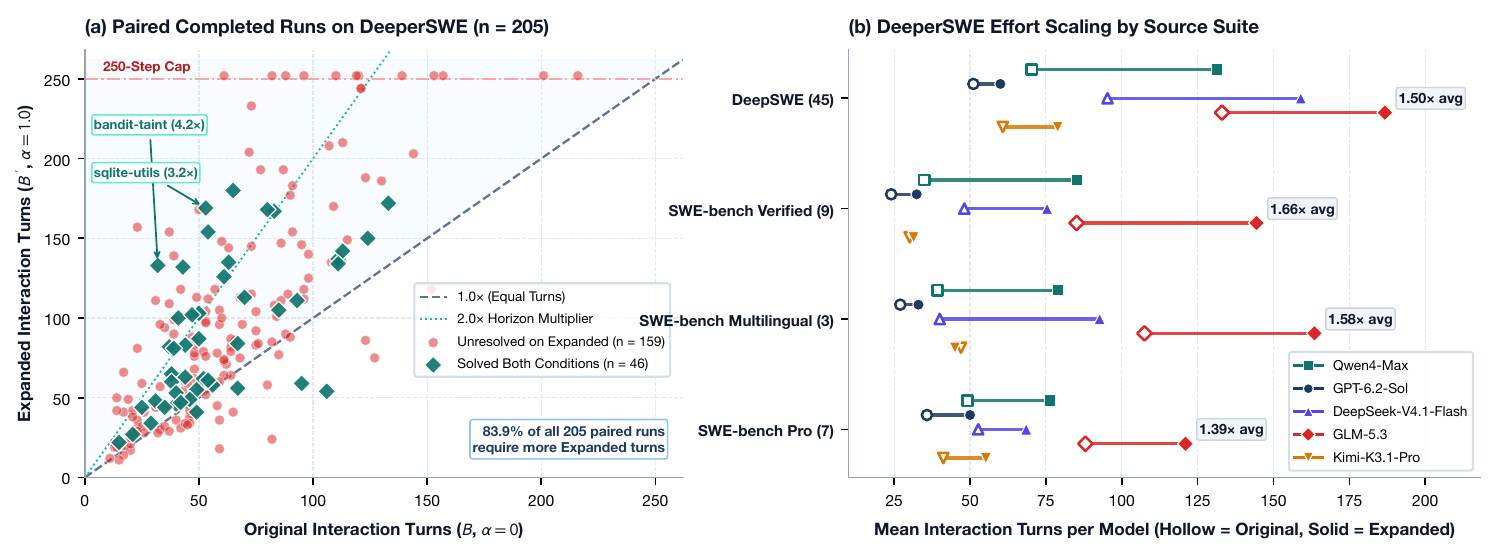}
\vspace{2pt}
\caption{\textbf{Paired completed trajectory shifts and per-suite interaction effort on \bench{}.} \textbf{(a)} Across all $205$ strictly paired completed runs on \bench{} ($64$ tasks $\times 5$ models), $83.9\%$ ($172/205$) require more interaction turns on Expanded ($B'$) than on Original ($B$), including solved-both pairs such as \texttt{bandit-interprocedural-taint-checks} ($32 \to 133$ turns, $4.2\times$) and \texttt{sqlite-utils-safe-import-checkpoints} ($53 \to 169$ turns, $3.2\times$). \textbf{(b)} Five-model mean turn scaling across all four source subsets of \bench{} ($1.39\times$--$1.66\times$).}
\label{fig:paired_turn_trajectories}
\end{figure}

Figure~\ref{fig:paired_turn_trajectories} plots all $205$ strictly paired completed episodes on \bench{}, and \mbox{Table~\ref{tab:case_studies}} summarizes representative trajectories across Python, Go, and TypeScript (including two $2$-file Python tasks from the $30$-task pre-filter Verified Hard diagnostic cohort analyzed in Appendix~C.2 and three multi-file \bench{} tasks). Boxes~4 and~5 walk through two end-to-end task pairs spanning $2$-file Python ORM reconstruction ($65$ removed LOC, Verified Hard cohort) and deep TypeScript multi-module synthesis ($5{,}402$ removed LOC across $14$ files in \bench{}).

\begin{table}[!htbp]
\centering
\scriptsize
\setlength{\tabcolsep}{3.8pt}
\resizebox{\textwidth}{!}{%
\begin{tabular}{@{}lllccc@{}}
\toprule
\textbf{Task (Suite / Language)} & \textbf{Orig.\ Solve} & \textbf{Exp.\ Solve} & \textbf{Orig.\ Turns} & \textbf{Exp.\ Turns} & \textbf{Observed Trajectory Pattern} \\
\midrule
\texttt{django\_\_django-12708} (VH$^\dagger$, Py) & $5/5$ pass & $1/5$ pass & $15$--$41$ & $17$--$153$ & $2$ files ($65$ LOC); only \texttt{GLM-5.3} solves ($41 \to 153$ turns, $3.7\times$) \\
\texttt{django\_\_django-15268} (VH$^\dagger$, Py) & $5/5$ pass & $1/5$ pass & $17$--$49$ & $16$--$150$ & $2$ files ($773$ LOC); \texttt{GLM-5.3} solves in $150$ turns ($3.1\times$) \\
\texttt{ansible/ansible} \texttt{e9e60012} (Pro, Py) & $5/5$ pass & $0/5$ pass & $19$--$47$ & $25$--$102$ & $22$ funcs ($556$ LOC, $3$ files); $100\%$ original pass $\to 0\%$ expanded \\
\texttt{navidrome/navidrome} \texttt{874b17b8} (Pro, Go) & $5/5$ pass & $0/5$ pass & $25$--$96$ & $32$--$112$ & $38$ funcs ($600$ LOC, $10$ files); $100\%$ original pass $\to 0\%$ expanded \\
\texttt{optique-conditional} (DeepSWE, TS) & $5/5$ pass & $1/5$ pass & $60$--$157$ & $100$--$252^*$ & $177$ funcs ($5{,}402$ LOC, $14$ files); only \texttt{GPT-6.2-Sol} solves \\
\bottomrule
\end{tabular}%
}
\vspace{2pt}
\caption{\textbf{Representative original-vs.-expanded trajectories across Python, Go, and TypeScript.} $^\dagger$Two-file tasks from the $30$-task pre-filter Verified Hard diagnostic cohort (Appendix~C.2). $^*$Logged trajectory length includes $2$ harness start/finish events atop the $250$-action cap.}
\label{tab:case_studies}
\end{table}

\begin{tcolorbox}[colback=NavyBlue!2, colframe=NavyBlue!65, title={\small\bfseries\raggedright Box 4: Walkthrough 1 --- Two-File ORM Reconstruction (\texttt{django\_\_django-12708}, Python, Verified Hard Cohort)}]
\scriptsize
\textbf{Unmodified Human Issue Description $I$ (Excerpt):} \emph{``Migration crashes deleting an \texttt{index\_together} if there is a \texttt{unique\_together} on the same fields\ldots\ It will fail at \texttt{django/db/backends/base/schema.py}, line 378, in \texttt{\_delete\_composed\_index()}, \texttt{ValueError: Found wrong number (2) of constraints}, as this one will find two constraints, the \texttt{\_uniq} and the \texttt{\_idx} one.''}
\vspace{3pt}

\textbf{Why the Original Task ($B$, $\alpha{=}0$) Is Solved by All $5/5$ Models in $15$--$41$ Turns:}\\
The issue traceback names the exact method and file. The developer gold patch $G$ modifies a \textbf{single dictionary argument} in \texttt{django/db/backends/base/schema.py}:\\[2pt]
\hspace*{0.8em}\texttt{- self.\_delete\_composed\_index(model, fields, \{"index": True\}, self.sql\_delete\_index)}\\
\hspace*{0.8em}\texttt{+ self.\_delete\_composed\_index(model, fields, \{"index": True, "unique": False\}, self.sql\_delete\_index)}\\[3pt]

\textbf{Functions Removed Along the Call Graph ($B'$, $3$ Methods Across $2$ Files, $65$ Removed LOC):}
\begin{enumerate}[leftmargin=1.4em,nosep,topsep=1pt]
  \item \texttt{django/db/backends/base/base.py:453--463} --- \texttt{BaseDatabaseWrapper.constraint\_checks\_disabled} ($6$ LOC, $\mu_{\text{sig}}$): context manager toggling foreign-key checks around schema table remakes.
  \item \texttt{django/db/backends/sqlite3/introspection.py:78--90} --- \texttt{DatabaseIntrospection.get\_table\_description} ($8$ LOC, $\mu_{\text{sig}}$): executes \texttt{PRAGMA table\_info(\%s)} and maps rows into \texttt{FieldInfo} tuples required by constraint parsing.
  \item \texttt{django/db/backends/sqlite3/introspection.py:342--419} --- \texttt{DatabaseIntrospection.get\_constraints} ($51$ LOC, $\mu_{\text{sig}}$): queries \texttt{sqlite\_master} and \texttt{PRAGMA index\_list}/\texttt{index\_info} to populate constraint metadata dictionaries consumed by \texttt{\_delete\_composed\_index}.
\end{enumerate}
\vspace{2pt}

\textbf{Five-Model Trajectory Divergence on $B'$ ($1/5$ Pass Default; $3/5$ Pass Under Breakage Warning \texttt{Exp+W}):}
\begin{itemize}[leftmargin=1.3em,nosep,topsep=1pt]
  \item \textbf{Default Expanded ($B'$):} Four models (\texttt{Qwen4-Max}, \texttt{GPT-6.2-Sol}, \texttt{DeepSeek-V4.1-Flash}, \texttt{Kimi-K3.1-Pro}) patch \texttt{schema.py} quickly ($17$--$44$ turns) or partially implement introspection without reconciling SQLite inline versus \texttt{PRAGMA index\_list} unique/index flags, failing official migration tests. Only \texttt{GLM-5.3} traces the full schema-editor $\to$ wrapper $\to$ SQLite introspection chain across $153$ turns ($3.7\times$ its $41$-turn original run) and reconstructs all three methods consistently.
  \item \textbf{With Breakage Warning (\texttt{Exp+W}):} Prompted to check related branch behavior, both \texttt{Qwen4-Max} and \texttt{GPT-6.2-Sol} run broader migration tests, observe the \texttt{NotImplementedError} tracebacks in \texttt{base.py} and \texttt{sqlite3/introspection.py}, and reconstruct the full $65$-LOC chain (Table~\ref{tab:vh30_flips}).
\end{itemize}
\end{tcolorbox}

\begin{tcolorbox}[colback=NavyBlue!2, colframe=NavyBlue!65, title={\small\bfseries\raggedright Box 5: Walkthrough 2 --- Deep Multi-Module Reconstruction (\texttt{dahlia/optique}, TypeScript, $5{,}402$ LOC)}]
\scriptsize
\textbf{Unmodified Human Issue Description $I$ (Summary):} Add conditional CLI option dependencies (\texttt{dependsOn \{ option, value \}}, compound \texttt{anyOf}/\texttt{allOf}, and primitives \texttt{requiredWhen}, \texttt{optionalWhen}, \texttt{conditionalOption} in \texttt{@optique/core/primitives}) supporting object-key or CLI-flag resolution across parser wrappers (e.g., \texttt{withDefault}), transitive chains ($A \to B \to C$), help/completion visibility filtering, and explicit falsy flag rejection (\texttt{-\/-flag=false}).
\vspace{3pt}

\textbf{Task Expansion ($B \to B'$):}
\begin{itemize}[leftmargin=1.3em,nosep,topsep=1pt]
  \item \textbf{Probing \& Removal Scale:} \sys{} probes $512$ reachable TypeScript functions on passing reference $R$, identifying $200$ target-failing hits and combining \textbf{$177$ non-overlapping functions} (\textbf{$152$ full deletions $\mu_{\text{del}}$} + $25$ signature stubs $\mu_{\text{sig}}$), removing \textbf{$5{,}402$ code lines} across parser combinators, usage-term metadata propagators, help formatters, and shell-completion walkers.
  \item \textbf{Specification Audit:} All $88$ failed test assertions produced during expanded evaluation were audited under the solver-visible boundary; \textbf{$88/88$ ($100.0\%$)} were verified as genuine \texttt{solution\_failure}s ($0$ false negatives).
\end{itemize}
\vspace{2pt}

\textbf{Five-Model Trajectory Divergence ($5/5$ Solve Original in $60$--$157$ Turns $\to$ Only \texttt{GPT-6.2-Sol} Solves Expanded):}
\begin{itemize}[leftmargin=1.3em,nosep,topsep=1pt]
  \item \textbf{Original ($B$):} With existing combinator, wrapper, and usage-term traversal code intact, all five models ($100\%$) implement the new conditional primitives and pass the full test suite in $60$--$157$ turns.
  \item \textbf{Expanded ($B'$, \bench{}):} Because $85.9\%$ ($152/177$) of removed functions are deleted completely via $\mu_{\text{del}}$, no stub tracebacks point to the missing propagation layers. \texttt{GLM-5.3} and \texttt{Qwen4-Max} exhaust the $250$-step budget searching and rebuilding parser helpers; \texttt{DeepSeek-V4.1-Flash} and \texttt{Kimi-K3.1-Pro} finish within budget ($100$--$168$ turns) after implementing surface \texttt{dependsOn} checks that fail wrapper-unwrapping (\texttt{withDefault}) and usage-term help-hiding checks. Only \texttt{GPT-6.2-Sol} reconstructs a consistent multi-module implementation passing $100\%$ of $T_{\text{eval}}$---and even under \texttt{Exp+W}, the other four models do not close this gap.
\end{itemize}
\end{tcolorbox}